\documentclass{ieeeconf}

\usepackage{algorithm}
\usepackage{algorithmic}
\usepackage{booktabs}
\usepackage{tabularx}
\usepackage{multirow}
\usepackage{pifont}
\usepackage[capitalize,nameinlink]{cleveref}
\crefname{equation}{}{}
\Crefname{equation}{Equation}{Equations}
\providecommand{\cmark}{\ding{51}}
\providecommand{\xmark}{\ding{55}}
\newcolumntype{Y}{>{\centering\arraybackslash}X}

\usepackage{booktabs}
\usepackage{tabularx}
\usepackage{xcolor}
\usepackage{colortbl}

\definecolor{results}{HTML}{DCEBFF}
\definecolor{semHeader}{HTML}{FFFFFF}
\definecolor{semPointNet}{HTML}{DCEBFF}   % 极浅蓝色
\definecolor{semPointNetPP}{HTML}{FFE5D6} % 极浅橙色
\definecolor{taskAverage}{HTML}{FFFFFF}
\definecolor{policyHeader}{HTML}{DCEBFF}
\definecolor{policyReal}{HTML}{F3F7FE}
\definecolor{policySim}{HTML}{FFE5D6}
\definecolor{runtimeHeader}{HTML}{DCEBFF}
\definecolor{runtimeStage}{HTML}{F3F7FE}
\definecolor{runtimeReview}{HTML}{FFE5D6}
\definecolor{runtimeTotal}{HTML}{EEEEEE}
\definecolor{oursSRBG}{HTML}{DCEBFF}
\definecolor{oursCRBG}{HTML}{FFE5D6}
\usepackage{booktabs,tabularx,array}
\usepackage[table]{xcolor}

\definecolor{traceBlue}{HTML}{DCEBFF}
\definecolor{traceOrange}{HTML}{FFE5D6}
\definecolor{traceGray}{HTML}{FFFFFF}

\usepackage{needspace}
\usepackage{makecell}
\usepackage{newfloat}
\usepackage{listings}
\newcolumntype{Z}{>{\raggedright\arraybackslash}X}
\lstdefinestyle{promptstyle}{basicstyle=\ttfamily\scriptsize,
columns=fullflexible,keepspaces=true,breaklines=true,breakatwhitespace=false,
showstringspaces=false,numbers=none,frame=none,aboveskip=2pt,belowskip=2pt,
xleftmargin=0pt,xrightmargin=0pt}

\makeatletter
\newenvironment{breakablealgorithm}
{%
    \par
    \Needspace{9\baselineskip}
    \addvspace{\intextsep}
    \begingroup
    \setlength{\parindent}{0pt}

    \refstepcounter{algorithm}

    \hrule height 0.8pt depth 0pt width \linewidth
    \kern 2pt

    \renewcommand{\caption}[2][\relax]{%
        \noindent
        {\raggedright
        \textbf{Algorithm~\thealgorithm:} ##2\par
        }%

        \ifx\relax##1\relax
            \addcontentsline{loa}{algorithm}{%
                \protect\numberline{\thealgorithm}##2%
            }%
        \else
            \addcontentsline{loa}{algorithm}{%
                \protect\numberline{\thealgorithm}##1%
            }%
        \fi

        \kern 2pt
        \hrule height 0.4pt depth 0pt width \linewidth
        \kern 2pt
    }%
}
{%
    \kern 2pt
    \hrule height 0.4pt depth 0pt width \linewidth
    \endgroup
    \addvspace{\intextsep}
}
\makeatother

\makeatletter

\newenvironment{breakablelisting}[1]
{%
    \par
    \Needspace{5\baselineskip}
    \addvspace{\intextsep}
    \begingroup
    \setlength{\parindent}{0pt}

    \refstepcounter{lstlisting}

    \hrule height 0.8pt depth 0pt width \linewidth
    \kern 2pt

    \noindent
    \parbox{\linewidth}{%
        \textbf{Listing~\thelstlisting:} #1%
    }\par

    \kern 2pt
    \hrule height 0.4pt depth 0pt width \linewidth
    \kern 3pt
}
{%
    \kern 3pt
    \hrule height 0.4pt depth 0pt width \linewidth

    \endgroup
    \addvspace{\intextsep}
}

\makeatother

\title{\texorpdfstring{SimFoundry:\\ Closed-Loop Simulation Generation with Embodied Program Validation}{SimFoundry: Closed-Loop Simulation Generation with Embodied Program Validation}}
\addauthor{Wei Liu\textsuperscript{*}}{1}
\addauthor{Jiaqi Cheng\textsuperscript{*}}{2}
\addauthor{Zhaoren Zhou}{3}
\addauthor{Shangze Li}{4}
\addauthor{Chuancheng Shi\textsuperscript{\ensuremath{\dagger}}
\thanks{* Equal contribution. $\dagger$ Corresponding author.}}{4}

\addaffiliation{1}{Faculty of Information Science and Computing, University of Macau}
\affiliationbreak
\addaffiliation{2}{Trustworthy and General Artificial Intelligence Lab, Westlake University}
\affiliationbreak
\addaffiliation{3}{School of Artificial Intelligence, Tianjin University of Science and Technology}
\affiliationbreak
\addaffiliation{4}{NExT++ Research Centre, National University of Singapore}

\affiliationbreak
\addaffiliation{5}{}{lv.ultimate.fun@gmail.com, alchemistapollo11@gmail.com}
\affiliationbreak
\addaffiliation{6}{}{zhaorenzhou1104@gmail.com, lshangze7@gmail.com, chuancheng1101@gmail.com}

\begin{document}
\maketitle
% \nolinenumbers

% 扩展双臂机器人操作能力需要大规模的动作轨迹，但是采集此类数据成本高昂
% 现有仿真管线不仅依赖耗费人工且缺乏操作语义的资产标注，其基于大语言模型生成的任务程序也常在物理执行中失败，导致高昂的反复仿真调试开销。
% 为此，本文提出闭环仿真生成框架 SimFoundry，将自动操作语义资产构建与具身程序验证结合。
% 从 RGB 观测出发，SimFoundry 重建可直接用于仿真的三维资产，并预测接触区域及功能轴、接近轴与侧向轴等操作语义，为程序合成提供结构化几何上下文。随后，框架通过“生成器-审查器-执行器”闭环，结合执行前静态审查与仿真驱动的失败诊断持续修正同一程序，并在环境变化与机器人感知抓取适配下生成经验证的有效轨迹。
% 实验表明，我们的方法在 52 项双臂任务与 5 种本体上显著提升了程序可靠性、跨本体执行成功率与优化效率，并有效赋能真机策略学习。

\begin{abstract}
Scaling bimanual robotic manipulation requires large-scale action trajectories, yet collecting such data is costly. Existing simulation pipelines rely on labor-intensive asset annotation lacking manipulation semantics, while LLM-generated task programs frequently fail during physical execution, incurring substantial iterative simulation-debugging overhead. To address these issues, we present SimFoundry, a closed-loop simulation generation framework that integrates automated manipulation-semantic asset construction with embodied program validation. Starting from RGB observations, SimFoundry reconstructs simulation-ready 3D assets and predicts manipulation semantics, including contact regions and functional, approach, and lateral axes to provide structured geometric context for program synthesis. A Generator-Reviewer-Executor loop then iteratively refines a single program through pre-execution static review and simulator-grounded failure diagnosis, generating validated trajectories under environment variation and robot-aware grasp adaptation.
Experiments show that our method improves program reliability, cross-embodiment execution success, and refinement efficiency across 52 bimanual tasks and five embodiments, while effectively facilitating real-robot policy learning.
\end{abstract}

% 随着双臂操作逐步迈向复杂与长程任务，海量且物理有效的动作轨迹已成为通用机器人学习的核心基础。机器人动作轨迹无法从互联网级数据集中直接获取，而数据不仅采集成本高、周期长，也难以泛化至多样的任务与机器人本体。因此，如何大规模生成可靠且符合物理规律的仿真轨迹仍然是一个亟待解决的挑战

% 现有面向机器人操作的仿真数据生成研究主要可分为两类：以资产与轨迹扩展为核心的仿真框架，以及基于大语言模型的任务程序生成方法。前者依托预定义资产或少量种子示教扩展数据规模，但引入新物体时仍依赖耗时的人工重建与标注，且传统物体表征普遍缺乏功能轴、语义接触区域及本体相关抓取约束等操作级信息。后者利用大模型自动合成任务逻辑与执行脚本，然而代码层面的语法正确并不代表物理执行成功，生成的程序常因姿态不可达、抓取不稳定或碰撞而在物理仿真中失败，迫使系统进行反复的试错调试。更为关键的是，现有管线普遍将资产语义准备与任务程序生成割裂处理，使得物理执行失败难以溯源至空间表征缺失或特定本体约束。

% 尽管近期部分研究尝试在程序生成中引入执行反馈以进行迭代修正，但纯仿真试错管线在效率与泛化性上仍面临显著瓶颈。一方面，将语法、接口调用等静态代码缺陷与碰撞、抓取滑落、双臂协同失调等物理失效混为一谈，并完全交由高开销的物理仿真器逐轮排查，不仅导致冗长的调试周期，也使错误根源难以精准归因。另一方面，现有工作大多针对单一固定机械臂定制任务逻辑，缺乏面向不同机器人运动学与夹爪构型的自适应机制，一旦切换机器人本体便需重新调整抓取位姿与运动规划约束。因此，要实现高效且可跨本体复用的仿真轨迹合成，亟需在仿真执行前引入静态逻辑与可行性审查，并结合结构化操作语义与多模态物理诊断构建分层验证闭环。

% 为解决上述瓶颈，本文提出闭环仿真数据生成框架 SimFoundry，将自动操作语义资产构建与分层具身程序验证紧密耦合。在前端，SimFoundry 从 RGB 观测出发重建可直接用于仿真的三维资产，并预测接触区域以及功能轴、接近轴和侧向轴等操作语义，为程序合成提供结构化几何上下文。在后端，框架通过生成器、审查器与执行器组成的闭环持续优化同一演化程序：生成器结合任务指令、三维资产、机器人配置与仿真接口生成初始代码；审查器在物理仿真前静态过滤语法、接口及可行性错误；执行器则在仿真运行中诊断多模态物理执行失败，二者的结构化反馈共同驱动程序迭代修正，直至执行成功或达到预算上限。通过验证的程序进一步融合环境变化与机器人感知抓取适配，批量合成跨本体的物理有效轨迹。本文的主要贡献总结如下：

\section{Introduction}

As bimanual manipulation~\cite{zhao2023aloha}
advances toward complex, long-horizon tasks,
abundant and physically valid action trajectories have become a core foundation for generalist robot learning.
Robotic action trajectories cannot be directly acquired from internet-scale
datasets, while collecting such data is not only costly and
time-consuming~\cite{khazatsky2024droid}, but also difficult
to generalize across diverse tasks and robotic embodiments.
Therefore, generating reliable, physically grounded simulation trajectories~\cite{chen2025robotwin2}
at scale remains an open challenge.

Existing simulation-based data generation research for robotic manipulation
can be broadly categorized into two paradigms: asset- and
trajectory-expansion frameworks~\cite{chen2025robotwin2,mandlekar2023mimicgen},
and LLM-driven task program generation
methods~\cite{liang2022codeaspolicies,wang2023gensim}.
The former scales data using predefined assets~\cite{chen2025robotwin2}
or limited seed demonstrations~\cite{mandlekar2023mimicgen}, yet introducing
novel objects still relies on time-consuming manual reconstruction and
annotation, while conventional object representations generally lack
manipulation-level information such as functional axes, semantic contact
regions, and embodiment-specific grasp constraints.
The latter leverages LLMs to automatically synthesize task logic and
execution scripts~\cite{huang2023voxposer}; however, syntactic correctness at the code level does
not ensure successful physical
execution~\cite{chen2024roboscript,huang2022innermonologue}, as generated
programs frequently fail in physics simulation due to unreachable poses,
unstable grasps, or collisions, forcing systems into iterative
trial-and-error debugging.
More critically, existing pipelines typically decouple asset semantic
preparation from task program generation, making physical execution
failures difficult to trace back to incomplete spatial representations
or embodiment-specific constraints.

\begin{figure}[t]
\centering
\includegraphics[width=0.98\linewidth]{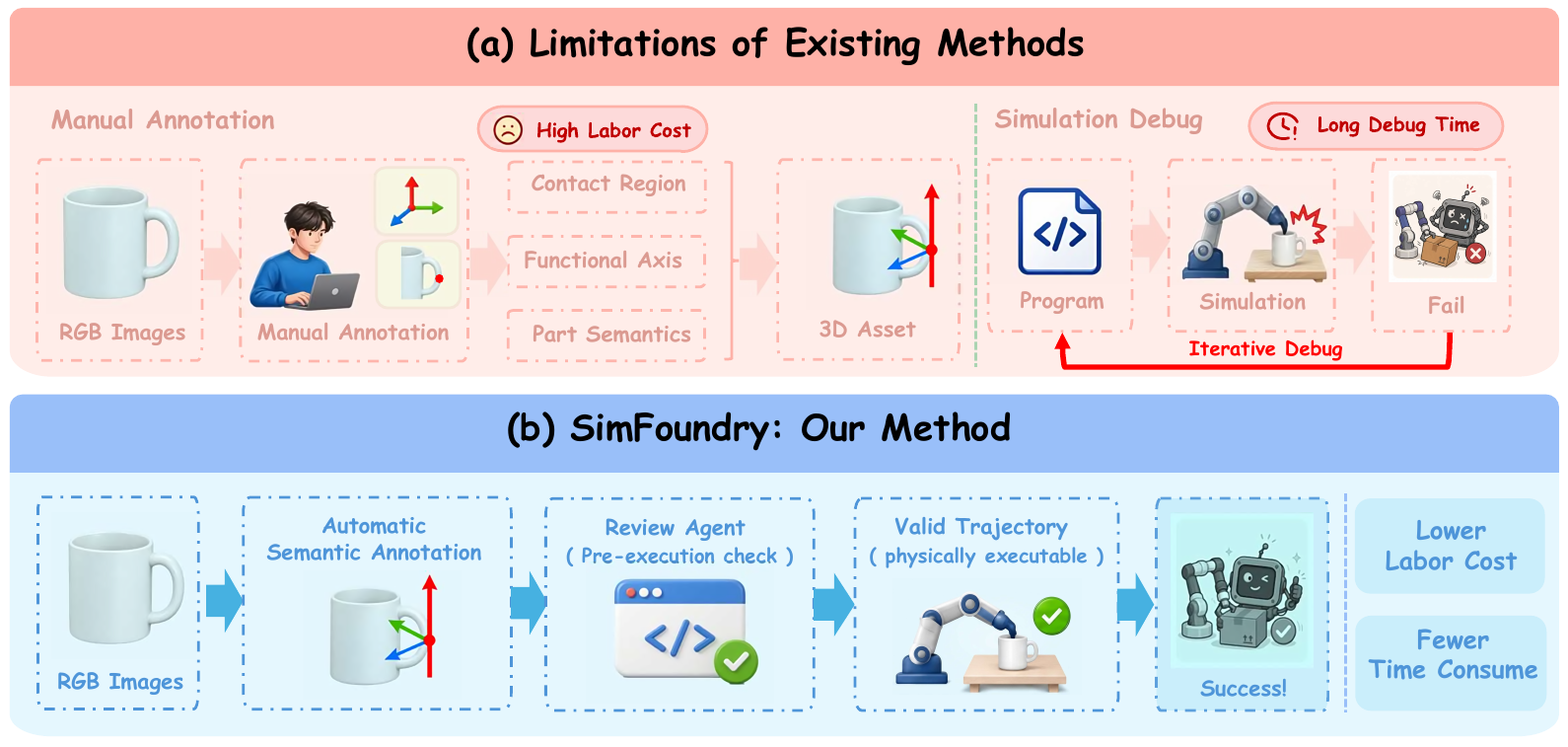}
\vspace{-0.3cm}
\caption{\textbf{Motivation of SimFoundry.}
(a) Manual annotation and iterative debugging incur high costs. (b) Automatic semantic annotation and pre-execution review reduce annotation effort and debugging time.}
\vspace{-0.2cm}
\label{fig:motivation}
\end{figure}

\begin{figure*}[t]
    \centering
    \includegraphics[width=0.99\linewidth]{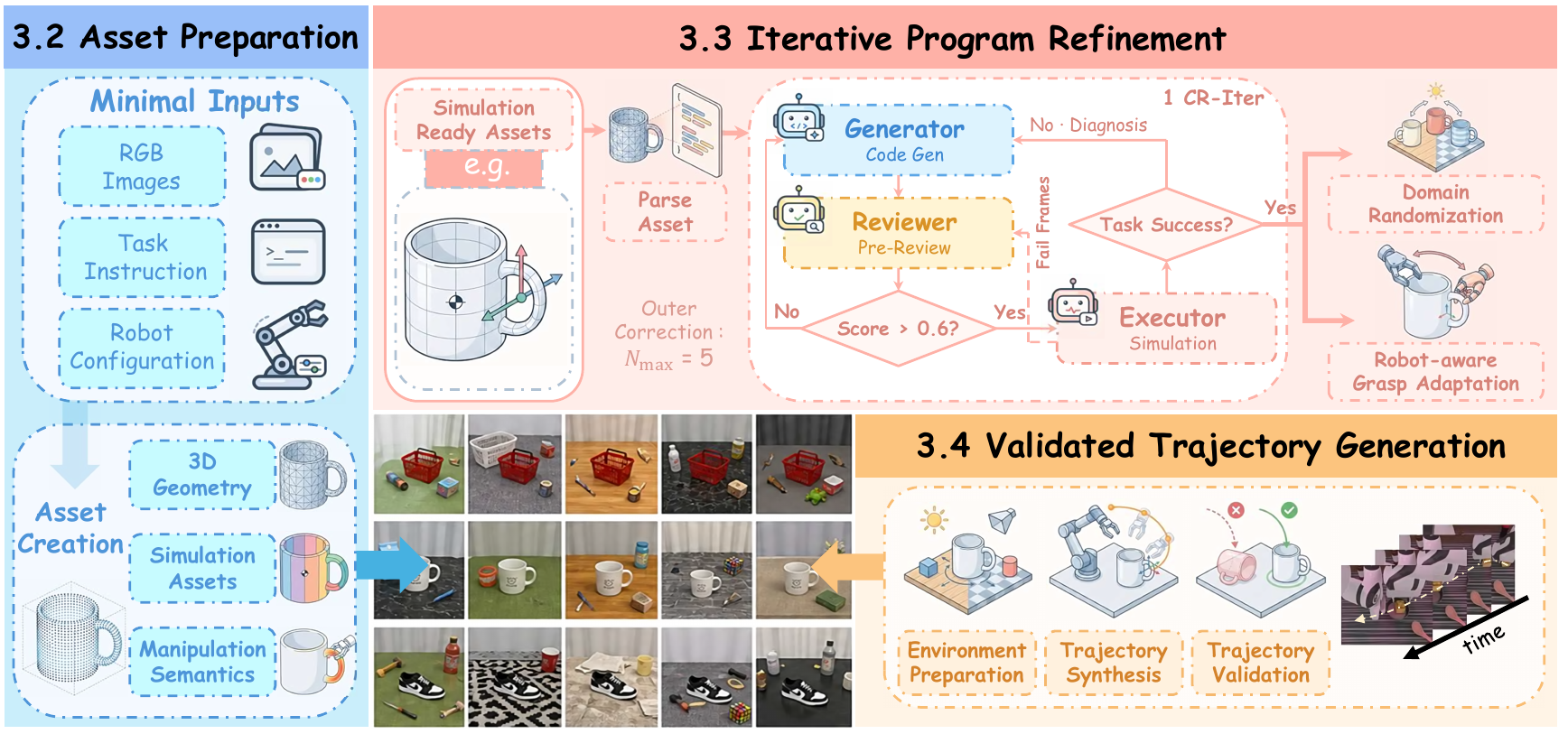}
    \vspace{-0.4cm}
    \caption{\textbf{Overview of SimFoundry.}
    SimFoundry constructs manipulation-ready assets and refines a single evolving program through internal review and embodied execution feedback. Internal Reviewer rounds are excluded from CR-Iter, while each simulator-involving outer correction
cycle counts as one CR-Iter. Validated programs are used to
generate simulation trajectories.}
    \label{fig:pipeline}
    \vspace{-0.2cm}
\end{figure*}

Although recent efforts have incorporated execution feedback~\cite{huang2022innermonologue,chen2024selfdebug} into iterative code refinement~\cite{madaan2023selfrefine}, pure trial-and-error simulation pipelines still face severe bottlenecks in efficiency and generalization. On one hand, conflating static code defects, such as invalid API calls or misconfigured parameters, with physical failures like collisions, unstable grasps, and dual-arm desynchronization forces expensive physics simulators to diagnose every error from scratch, resulting in prolonged debugging cycles and ambiguous failure attribution. On the other hand, existing pipelines largely tailor task logic to a single fixed embodiment without kinematic or gripper-aware adaptation, requiring manual re-tuning of grasp poses and motion constraints whenever the robotic platform changes. Consequently, scalable and cross-embodiment trajectory synthesis calls for a hierarchical validation loop that filters logical and feasibility errors prior to simulation while pairing structured manipulation semantics with multimodal physical diagnosis.

To address these bottlenecks, we propose SimFoundry, a closed-loop
simulation data generation framework that tightly couples automated manipulation-semantic asset construction with hierarchical embodied program validation (Fig.~\ref{fig:motivation}). At the front end, SimFoundry reconstructs simulation-ready 3D assets from RGB observations and predicts manipulation-oriented semantics, including contact regions as well as functional, approach, and lateral axes, to provide structured geometric context for program synthesis. At the back end, a loop consisting of a Generator, a Reviewer, and an Executor iteratively refines a single evolving program. Specifically, the Generator synthesizes an initial program conditioned on the task instruction, assets, robot configuration, and simulator interfaces; the Reviewer statically filters syntactic, API, and feasibility errors prior to simulation; and the Executor diagnoses multimodal physical failures during simulation rollouts. Their structured feedback jointly updates the program until execution succeeds or the refinement budget is exhausted. Validated programs are subsequently instantiated under environment variation and robot-aware grasp adaptation to generate physically valid trajectories across embodiments. Our main contributions are summarized as follows:
\begin{itemize}
    \item We present SimFoundry, a closed-loop framework combining static review and physical diagnosis to iteratively refine LLM-generated simulation programs.

    \item We build manipulation-semantic 3D assets from RGB images and integrate robot-aware grasp adaptation to synthesize validated cross-embodiment trajectories.

    \item Experiments across 52 tasks, five embodiments, and real robots demonstrate strong gains in program reliability, refinement efficiency, and policy learning.
\end{itemize}

\section{Related Work}
\noindent\textbf{Simulation Data and Manipulation Assets.}
Simulation platform 
RoboTwin 2.0~\cite{chen2025robotwin2} provide standardized manipulation
environments, curated object libraries, and domain randomization,
while MimicGen~\cite{mandlekar2023mimicgen} amplifies limited seed
demonstrations across varied scene configurations.
Single-image reconstruction methods such as InstantMesh~\cite{xu2024instantmesh}
recover 3D geometry from RGB inputs.
Relational keypoint representations~\cite{huang2024rekep} further specify interpretable manipulation constraints, and
Gen2Sim~\cite{katara2024gen2sim} links image-derived asset reconstruction with task creation. Yet most approaches rely on curated assets or demonstrations and decouple fine-grained manipulation semantics from nested program validation.

\noindent\textbf{Program Generation and Validation.}
LLMs have been widely adopted to synthesize robot task plans and
executable programs, ranging from
Code as Policies~\cite{liang2022codeaspolicies} to automated simulation task and
code generators such as GenSim~\cite{wang2023gensim},
GenSim2~\cite{hua2024gensim2}, and
RoboScript~\cite{chen2024roboscript}.
RoboGen~\cite{wang2024robogen} automates generative simulation.
Closed-loop frameworks~\cite{chen2025robotwin2,huang2022innermonologue}
further incorporate execution feedback for iterative refinement.
Nevertheless, existing systems largely operate on predefined assets and
lack pre-execution static filtering.
In contrast, SimFoundry couples RGB-derived manipulation-semantic assets
with static review and embodied physical diagnosis prior to trajectory
collection.

\section{Method}
\subsection{Overall Framework}

As illustrated in Figure~\ref{fig:pipeline}, SimFoundry transforms RGB
observations, task instructions, and robot configurations into validated
trajectories through manipulation-oriented asset preparation,
Generator--Reviewer--Executor program refinement, and trajectory
generation with environment variation and robot-aware grasp adaptation.

\subsection{Asset Preparation and Semantic Annotation}
\label{sec:automatic_semantic_annotation}

From RGB observations, SimFoundry reconstructs textured meshes and
builds scale-normalized assets with physical properties, collision
geometry, and manipulation semantics:
\begin{equation}
\begin{aligned}
\mathcal{A}_i
&=
\left(
\mathcal{M}_i,
\mathcal{C}_i,
\mathcal{S}_i
\right),\\
\mathcal{S}_i
&=
\left(
\mathbf{a}_i^{f},
\mathbf{a}_i^{p},
\mathbf{a}_i^{a},
\mathbf{a}_i^{l},
\mathcal{P}_i^{c},
\chi_i
\right).
\end{aligned}
\label{eq:asset_semantics}
\end{equation}
$\mathcal{M}_i$ is the textured mesh; $\mathcal{C}_i$ contains collision
geometry and physical properties. $\mathcal{S}_i$ encodes functional,
part, approach, and lateral axes, contact regions, and interaction
constraints.

\begin{table*}[!t]
\centering
\caption{\textbf{Task success rate (SR) and CR-Iter.} We compare RoboTwin 2.0 (RT2.0) and SimFoundry (Ours) across 52 bimanual manipulation tasks. CR-Iter counts simulator invocations, excluding internal reviews, and is averaged over ten independent runs per task. The last row reports the means across tasks.}
\label{tab:cr_iter_full}

\scriptsize
\setlength{\tabcolsep}{3.2pt}

\begin{tabularx}{\textwidth}{
>{\raggedright\arraybackslash}X |
c >{\columncolor{oursSRBG}}c |
c >{\columncolor{oursSRBG}}c |
>{\raggedright\arraybackslash}X |
c >{\columncolor{oursSRBG}}c |
c >{\columncolor{oursSRBG}}c |
>{\raggedright\arraybackslash}X |
c >{\columncolor{oursSRBG}}c |
c >{\columncolor{oursSRBG}}c
}

\toprule

\multirow{2}{*}{\textbf{Task}}
& \multicolumn{2}{c|}{\textbf{SR $\uparrow$}}
& \multicolumn{2}{c|}{\textbf{CR-Iter $\downarrow$}}
& \multirow{2}{*}{\textbf{Task}}
& \multicolumn{2}{c|}{\textbf{SR $\uparrow$}}
& \multicolumn{2}{c|}{\textbf{CR-Iter $\downarrow$}}
& \multirow{2}{*}{\textbf{Task}}
& \multicolumn{2}{c|}{\textbf{SR $\uparrow$}}
& \multicolumn{2}{c}{\textbf{CR-Iter $\downarrow$}} \\
\cmidrule(lr){2-3}
\cmidrule(lr){4-5}
\cmidrule(lr){7-8}
\cmidrule(lr){9-10}
\cmidrule(lr){12-13}
\cmidrule(lr){14-15}
& \textbf{RT2.0}
& \multicolumn{1}{c|}{\textbf{Ours}}
& \textbf{RT2.0}
& \multicolumn{1}{c|}{\textbf{Ours}}
&
& \textbf{RT2.0}
& \multicolumn{1}{c|}{\textbf{Ours}}
& \textbf{RT2.0}
& \multicolumn{1}{c|}{\textbf{Ours}}
&
& \textbf{RT2.0}
& \multicolumn{1}{c|}{\textbf{Ours}}
& \textbf{RT2.0}
& \multicolumn{1}{c}{\textbf{Ours}} \\
\midrule

Adjust Bottle & 0.66 & \textbf{0.74} & 3.70 & \textbf{2.50}
& Open Laptop & 0.68 & \textbf{0.72} & 3.70 & \textbf{1.80}
& Place Fan & 0.68 & \textbf{0.74} & 3.10 & \textbf{2.00} \\

Beat Block Hammer & 0.62 & \textbf{0.72} & 3.10 & \textbf{2.40}
& Open Microwave & 0.57 & \textbf{0.67} & 3.60 & \textbf{2.90}
& Place Mouse Pad & 0.82 & \textbf{0.84} & 2.90 & \textbf{2.00} \\

Blocks Ranking RGB & 0.60 & \textbf{0.68} & 3.20 & \textbf{2.10}
& Pick Diverse Bottles & 0.62 & \textbf{0.68} & 2.70 & \textbf{2.20}
& Place Object Basket & 0.52 & \textbf{0.64} & 3.90 & \textbf{2.30} \\

Blocks Ranking Size & 0.52 & \textbf{0.60} & 2.80 & \textbf{2.50}
& Pick Dual Bottles & 0.62 & \textbf{0.74} & 3.70 & \textbf{1.70}
& Place Object Scale & 0.80 & 0.80 & 2.30 & 2.30 \\

Click Alarmclock & 0.28 & \textbf{0.84} & 2.80 & \textbf{2.30}
& Place A2B Left & 0.78 & \textbf{0.80} & 2.90 & \textbf{2.10}
& Place Object Stand & 0.60 & \textbf{0.68} & 3.10 & \textbf{2.40} \\

Click Bell & 0.28 & \textbf{0.84} & 2.50 & \textbf{2.20}
& Shake Bottle & 0.62 & \textbf{0.70} & 3.50 & \textbf{2.30}
& Place Phone Stand & 0.60 & \textbf{0.62} & 2.90 & 3.00 \\

Dump Bin Bigbin & 0.20 & \textbf{0.72} & 2.40 & \textbf{2.30}
& Stack Blocks Two & 0.70 & \textbf{0.74} & 3.30 & \textbf{2.60}
& Place Shoe & 0.66 & \textbf{0.72} & 3.30 & \textbf{2.30} \\

Grab Roller & 0.65 & \textbf{0.70} & 3.80 & \textbf{2.90}
& Stack Blocks Three & 0.68 & \textbf{0.74} & 3.40 & \textbf{2.40}
& Press Stapler & 0.50 & \textbf{0.62} & 2.60 & 2.70 \\

Handover Block & 0.60 & \textbf{0.70} & 3.60 & \textbf{2.00}
& Place A2B Right & 0.76 & \textbf{0.78} & 3.70 & \textbf{2.20}
& Put Bottles Dustbin & 0.60 & \textbf{0.63} & 2.50 & 2.70 \\

Handover Mic & 0.53 & \textbf{0.68} & 3.10 & \textbf{1.90}
& Place Bread Basket & 0.74 & \textbf{0.82} & 3.20 & \textbf{2.00}
& Put Object Cabinet & 0.66 & \textbf{0.70} & 3.60 & \textbf{1.80} \\

Hanging Mug & 0.48 & \textbf{0.64} & 3.50 & \textbf{2.00}
& Place Bread Skillet & 0.66 & \textbf{0.70} & 3.20 & \textbf{2.40}
& Rotate QRcode & 0.58 & \textbf{0.70} & 3.10 & \textbf{2.20} \\

Shake Bottle Horiz. & 0.62 & \textbf{0.68} & 3.10 & \textbf{2.50}
& Place Burger Fries & 0.48 & \textbf{0.53} & 3.20 & \textbf{3.00}
& Scan Object & 0.46 & \textbf{0.58} & 3.80 & \textbf{2.60} \\

Clean Desktop & \textbf{1.00} & \textbf{1.00} & 2.90 & \textbf{2.30}
& Place Can Basket & 0.78 & \textbf{0.80} & 2.80 & \textbf{2.20}
& Stack Bowls Two & 0.66 & \textbf{0.76} & 3.20 & \textbf{1.90} \\

Lift Pot & 0.74 & \textbf{0.80} & 3.10 & \textbf{2.00}
& Place Cans Plasticbox & 0.60 & \textbf{0.70} & 3.80 & \textbf{1.90}
& Stack Bowls Three & 0.52 & \textbf{0.64} & 2.70 & \textbf{2.20} \\

Move Can Pot & 0.76 & \textbf{0.84} & 3.40 & \textbf{1.40}
& Place Container Plate & 0.76 & \textbf{0.80} & 3.00 & \textbf{1.90}
& Stamp Seal & 0.58 & \textbf{0.70} & 2.90 & \textbf{2.20} \\

Move Pillbottle Pad & 0.86 & 0.86 & 2.00 & \textbf{1.80}
& Place Dual Shoes & 0.54 & \textbf{0.64} & 3.20 & \textbf{2.10}
& Turn Switch & 0.60 & \textbf{0.72} & 2.90 & \textbf{1.90} \\

Move Playingcard Away & 0.60 & \textbf{0.70} & 3.20 & \textbf{2.00}
& Place Empty Cup & 0.82 & 0.80 & 2.40 & 2.70
& Sweep Floor Garbage & \textbf{1.00} & \textbf{1.00} & 2.70 & \textbf{1.60} \\

Move Stapler Pad & 0.80 & 0.80 & 2.90 & \textbf{2.20}& --------------- & - & - & - & -
& --------------- & - & - & - & - \\
% & \multicolumn{5}{c|}{}
% & \multicolumn{5}{c}{} \\

\midrule
\textbf{Average}
& 0.64 & \textbf{0.73}
& 3.11 & \textbf{2.23}
& \textbf{Average}
& 0.64 & \textbf{0.73}
& 3.11 & \textbf{2.23}
& \textbf{Average}
& 0.64 & \textbf{0.73}
& 3.11 & \textbf{2.23} \\

\bottomrule
\end{tabularx}
\end{table*}

% \begin{figure}[t]
%     \centering
%     \includegraphics[width=0.9\linewidth]
%     {AuthorKit27/Figures/details.png}
%     \caption{\textbf{Manipulation-oriented semantic annotations of digital assets.}
% Red, green, and blue arrows denote functional, approach, and lateral axes, respectively; purple markers indicate semantic contact points. These annotations provide geometric context for program generation and robot-aware grasp adaptation.}
%     \label{fig:semantics}
% \end{figure}

The reconstructed mesh is converted to a point cloud for semantic
prediction. PointNet++~\cite{qi2017pointnetpp} with an attention--MLP
decoder based on self-attention~\cite{vaswani2017attention} maps the point cloud $\mathbf{P}\in\mathbb{R}^{N\times6}$ to
\begin{equation}
\begin{aligned}
\mathbf{H} &= E_{\phi}(\mathbf{P}),\\
\hat{\mathbf{s}}_{\mathrm{pred}}
&=D_{\eta}\!\left(
\operatorname{SelfAttn}([\mathbf{z}_0;\mathbf{H}])_0
\right).
\end{aligned}
\label{eq:automatic_semantic_inference}
\end{equation}
Here, $E_{\phi}$ is the PointNet++ encoder, $\mathbf{z}_0$ is a learnable
aggregation token, subscript $0$ selects its updated representation, and
$D_{\eta}$ is the output MLP. The predicted vector is represented as
\begin{equation}
\hat{\mathbf{s}}_{\mathrm{pred}}
=\left[\hat{\mathbf{p}}^{c},\hat{\mathbf{q}}^{f},
\hat{\mathbf{q}}^{a},\hat{\mathbf{q}}^{l}\right]\in\mathbb{R}^{15}.
\label{eq:semantic_prediction_target}
\end{equation}
The output contains a 3D contact position and three 4D quaternions for
functional, approach, and lateral orientations; remaining semantic
attributes are supplied separately. The predicted quaternions are
normalized and converted to rotation matrices to obtain the corresponding
semantic directions.

\subsection{Iterative Program Refinement}
\label{sec:program_refinement}

SimFoundry refines a single program through simulation-free review and
execution-driven correction. At outer cycle $j$, the task and context are
\begin{equation}
\begin{aligned}
\mathcal{T}&=(\ell,\mathcal{O},\rho,\psi),\\
q_j&=(\ell,\mathcal{A},\rho,\psi,\mathcal{D}_{\mathrm{api}},h_j).
\end{aligned}
\label{eq:task_context}
\end{equation}
Here, $\ell,\mathcal{O},\rho,\psi,\mathcal{A},\mathcal{D}_{\mathrm{api}}$,
and $h_j$ denote the instruction, task objects, embodiment, completion
predicate, assets, APIs, and correction history, respectively.
The frozen Generator initializes the program:
\begin{equation}
c_{j,0}=G_{\theta}(q_j).
\end{equation}
At internal round $m$, the Reviewer returns a score and structured feedback:
\begin{equation}
\left(
s^{\mathrm{rev}}_{j,m},
f^{\mathrm{rev}}_{j,m}
\right)
=
R(c_{j,m},q_j,\mathcal{V}^{\mathrm{fail}}_{j-1}),
\qquad
s^{\mathrm{rev}}_{j,m}\in[0,1].
\end{equation}
$\mathcal{V}^{\mathrm{fail}}_{j-1}$ contains the preceding execution's
failure-window images, remains fixed during internal review, and is
initially empty. The Reviewer checks API semantics, task consistency,
and embodiment-specific feasibility risks. Acceptance requires a score
above the threshold and no critical issues:
\begin{equation}
\begin{aligned}
s^{\mathrm{rev}}_{j,m}&>\gamma,\qquad\gamma=0.6,\\
\operatorname{CriticalIssues}(f^{\mathrm{rev}}_{j,m})&=\varnothing.
\end{aligned}
\end{equation}
Otherwise, if another review round remains, the Generator revises through
the context-update operator $U_{\mathrm{rev}}$:
\begin{equation}
c_{j,m+1}
=
G_{\theta}
\left(
U_{\mathrm{rev}}
(q_j,c_{j,m},f^{\mathrm{rev}}_{j,m})
\right).
\end{equation}
The first review-passed program $\bar{c}_j$ is executed under environment
configuration $\omega_j$:
\begin{equation}
\tau_j
=
E(\bar{c}_j,\mathcal{A},\rho,\omega_j),
\end{equation}
and validated against the embodiment-feasible trajectory set
$\mathcal{P}_{\rho}$ and completion predicate:
\begin{equation}
y_j
=
\mathbb{I}
\left[
\tau_j\in\mathcal{P}_{\rho}
\land
\psi(\tau_j)=1
\right].
\end{equation}
On failure ($y_j=0$), the Executor diagnoses visual and state evidence,
using event-associated frames or complete execution videos, and updates
the generation context:
\begin{equation}
f^{\mathrm{exec}}_j
=
F_{\mathrm{exec}}(\tau_j),
\qquad
q_{j+1}
=
U_{\mathrm{exec}}
(q_j,\bar{c}_j,f^{\mathrm{exec}}_j).
\end{equation}
$U_{\mathrm{exec}}$ updates the context, and failure-window images are
retained for the next outer cycle. Refinement terminates upon execution
success, $M_{\mathrm{rev}}$ reviews without acceptance, or $N_{\max}$
simulator invocations. Each invocation counts as one CR-Iter; internal
reviews are excluded.

SimFoundry generates \texttt{play\_once()} from task context and APIs
without accessing existing task implementations. Scene initialization,
low-level control, and the fixed benchmark predicate $\psi$ remain
external to program generation.

\subsection{Validated Trajectory Generation}
\label{sec:simulation_generation}

Validated programs are instantiated under environment variation.
Each episode samples $\boldsymbol{\omega}\sim p_{\Omega}$ over appearance,
lighting, workspace, clutter, and language variations, and selects an
embodiment-compatible grasp:
\begin{equation}
\begin{aligned}
g_{\rho}^{*}
=
\underset{g\in\mathcal{G}(\mathcal{S}_i)}
{\arg\min}
\quad &
C_{\rho}(g)\\
\mathrm{s.t.}
\quad &
g\in
\mathcal{K}_{\rho}
\cap
\mathcal{C}_{\mathrm{free}}.
\end{aligned}
\label{eq:grasp_adaptation}
\end{equation}
Here, $C_{\rho}$, $\mathcal{G}(\mathcal{S}_i)$, $\mathcal{K}_{\rho}$,
and $\mathcal{C}_{\mathrm{free}}$ denote planning cost, semantic grasp
candidates, reachable grasps, and collision-free configurations,
respectively. An empty feasible set indicates planning failure.
Execution records observations, states, actions, instructions, and
environment parameters, retaining only physically feasible trajectories
satisfying the completion predicate.

\section{Experiments and Analysis}
\label{sec:experiments}

\subsection{Implementation Details}
\label{sec:setting}

\noindent\textbf{Datasets.}
Following RoboTwin~2.0~\cite{chen2025robotwin2}, we extend its 50-task bimanual manipulation benchmark with \textit{Clean Desktop} and \textit{Sweep Floor Garbage}. The 52-task studies use ten runs per task; the ten-task cross-robot study uses ten runs on each of five embodiments. OmniObject3D~\cite{wu2023omniobject3d} and the OmniObject3D-V2 collection evaluate reconstruction; annotated point clouds evaluate semantic prediction. Generated and real demonstrations train pi05~\cite{black2025pi05} for both cleaning tasks on Galbot G1, with ten real-robot tests per training configuration.

\noindent\textbf{Baselines.}
We compare against RoboTwin~2.0's simulation-feedback expert-code
generation pipeline under our evaluation protocol. Execution-only,
Reviewer-only, and combined feedback test channel composition.
Nine reconstruction backbones and
PointNet~\cite{qi2017pointnet}/PointNet++~\cite{qi2017pointnetpp}
with two decoders test component selection; simulation-only, real-only,
and mixed demonstrations test downstream utility.

\noindent\textbf{Evaluation Metrics.}
ASR measures affordance realization; ASR@5 measures success within five
sequential corrections, not ranked samples. Task/cross-robot success
measures completed episodes. CR-Iter counts simulator invocations,
excluding internal reviews; token consumption includes every role's
input/output tokens, and wall-clock time covers the complete trial.
CD and NC assess
geometry; LPIPS~\cite{zhang2018lpips} and PSNR assess
renderings. CPE/ACS measure contact-position/orientation accuracy;
collision-free rate, endpoint error, and real-robot success assess
trajectory quality and learning utility. Program metrics use our stated
protocol, rather than RoboTwin's ranked-program definitions.

\noindent\textbf{Hyperparameters.}
GPT-5.6~\cite{openai2026gpt56} generates programs; RoboBrain2.5-8B~\cite{robobrain2026robobrain}
reviews and diagnoses executions. We select Hyper3D~\cite{hyper3drodin}
and PointNet++ with attention--MLP. The fixed gate $\gamma=0.6$ rejects
critical issues; $M_{\mathrm{rev}}=5$ bounds review overhead. Inspired by
RoboTwin's bounded refinement, $N_{\max}=5$ caps simulator calls equally
across controls, without claiming equal LM computation. These are fixed
operating settings, not sensitivity-optimized values.

\begin{figure}[t]
    \centering
    \includegraphics[width=0.96\linewidth]{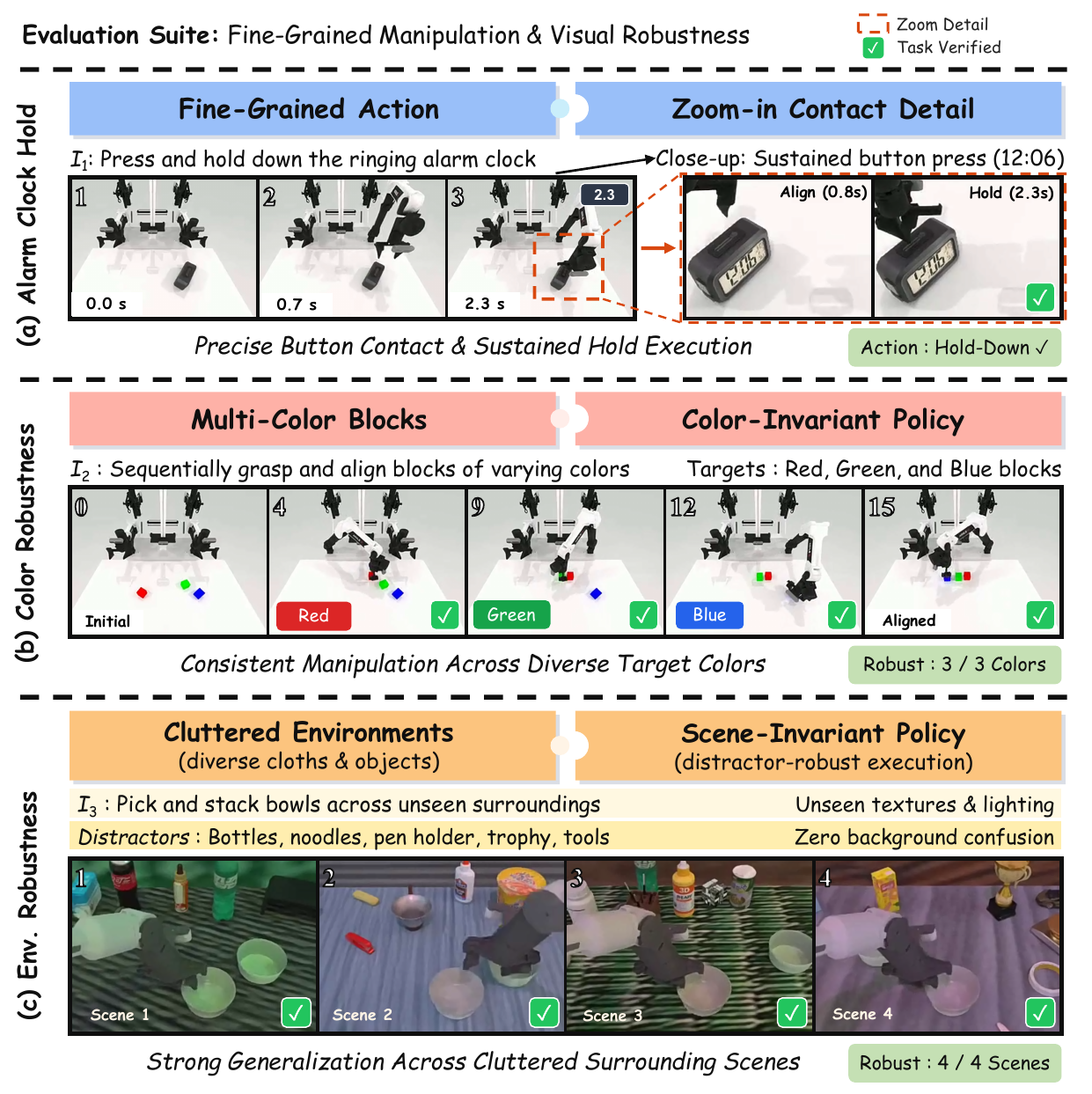}
    \vspace{-0.4cm}
    \caption{\textbf{Task-conditioned trajectories.} (a) The robot presses and holds the alarm clock button. (b) It grasps the red, green, and blue blocks in sequence and aligns them in a row. (c) It stacks bowls in four cluttered scenes with varying textures, lighting, and distractors.}
    \vspace{-0.2cm}
    \label{fig:task_conditioned_trajectories}
\end{figure}

\subsection{Quantitative Results}

To evaluate the effectiveness of SimFoundry in improving program reliability and refinement efficiency, we conduct comparative experiments against RoboTwin 2.0 across 52 bimanual manipulation tasks. As shown in Table~\ref{tab:cr_iter_full}, SimFoundry improves the average task success rate from 64\% to 73\% while reducing the average CR-Iter from 3.11 to 2.23, corresponding to a 28.3\% reduction in simulator invocations. Specifically, SimFoundry achieves higher success rates on 46 out of 52 tasks and requires fewer simulator invocations on 47 tasks, with particularly pronounced success rate improvements on contact-sensitive tasks such as Click Alarmclock, Click Bell, and Dump Bin Bigbin. These results demonstrate the effectiveness of hierarchical embodied program validation in improving program reliability while reducing iterative simulation-debugging overhead through pre-execution static review and simulator-grounded failure diagnosis.

\subsection{Qualitative Results}
SimFoundry executes validated programs in simulation to generate task-conditioned trajectories. We examine intermediate actions and final object configurations for three bimanual manipulation tasks. In Fig.~\ref{fig:task_conditioned_trajectories}(a), the robot aligns its gripper with the alarm clock button and presses it. The close-up shows that the button remains depressed through the final frame, satisfying the press-and-hold instruction. In Fig.~\ref{fig:task_conditioned_trajectories}(b), the robot grasps the red, green, and blue blocks in sequence. It places each block next to the previous one, forming a single row. Fig.~\ref{fig:task_conditioned_trajectories}(c) compares bowl-stacking trajectories across four cluttered scenes with varying surface textures, lighting, and distractor types and locations. The robot successfully stacks the bowls in all four scenes.

\begin{table}[!t]
\centering
\caption{
\textbf{Ablation of refinement signals.} We compare execution feedback alone (E), review feedback alone (R), and multimodal review combined with execution feedback (MR + E) on RoboTwin 2.0.
}
\label{tab:ablation_combined}

\resizebox{\linewidth}{!}{
\begin{tabular}{lccc}
\toprule
\textbf{Refinement Signal}
& \textbf{ASR $\uparrow$}
& \textbf{ASR@5 $\uparrow$}
& \textbf{CR-Iter $\downarrow$} \\
\midrule

% \multirow{3}{*}{R1.0}
% & E
% & 47.4\%
% & 57.6\%
% & 1.00 \\

% & R + E
% & 60.4\%
% & 71.4\%
% & 3.23 \\

% & MR + ME
% & 63.9\%
% & 74.2\%
% & 3.30 \\

% \midrule

E
& 66.3\%
& 72.9\%
& 3.11 \\

R
& 69.7\%
& 76.1\%
& 2.87 \\

\cellcolor{semPointNet}\textbf{MR + E (Ours)}
& \cellcolor{semPointNet}\textbf{75.2\%}
& \cellcolor{semPointNet}\textbf{82.6\%}
& \cellcolor{semPointNet}\textbf{2.22} \\

\bottomrule
\end{tabular}
}
\end{table}

% \begin{table}[t]
% \centering
% \caption{Encoder--decoder ablation for manipulation-semantic
% prediction. CPE measures contact-position error; ACS measures
% mean semantic-axis cosine similarity.}
% \label{tab:semantic_architecture_ablation}

% \small
% \renewcommand{\arraystretch}{1.25}
% \setlength{\tabcolsep}{4pt}

% \begin{tabularx}{\linewidth}{
%     >{\raggedright\arraybackslash}X
%     >{\raggedright\arraybackslash}X
%     >{\centering\arraybackslash}X
%     >{\centering\arraybackslash}X
% }
% \toprule
% \rowcolor{semHeader}
% \textbf{Encoder}
% & \textbf{Decoder}
% & \textbf{CPE $\downarrow$}
% & \textbf{ACS $\uparrow$} \\
% \midrule

% \rowcolor{semPointNetPP}
% PointNet
% & MLP
% & 0.0387
% & 0.6460 \\

% \rowcolor{semPointNetPP}
% PointNet
% & Attn + MLP
% & 0.0332
% & 0.8700 \\

% \addlinespace[2pt]

% \rowcolor{semPointNet}
% PointNet++
% & MLP
% & \underline{0.0278}
% & \underline{0.9124} \\

% \rowcolor{semPointNet}
% PointNet++
% & Attn + MLP
% & \textbf{0.0223}
% & \textbf{0.9732} \\

% \bottomrule
% \end{tabularx}
% \end{table}

\begin{figure}[t]
\centering
\includegraphics[
    width=0.95\linewidth
]{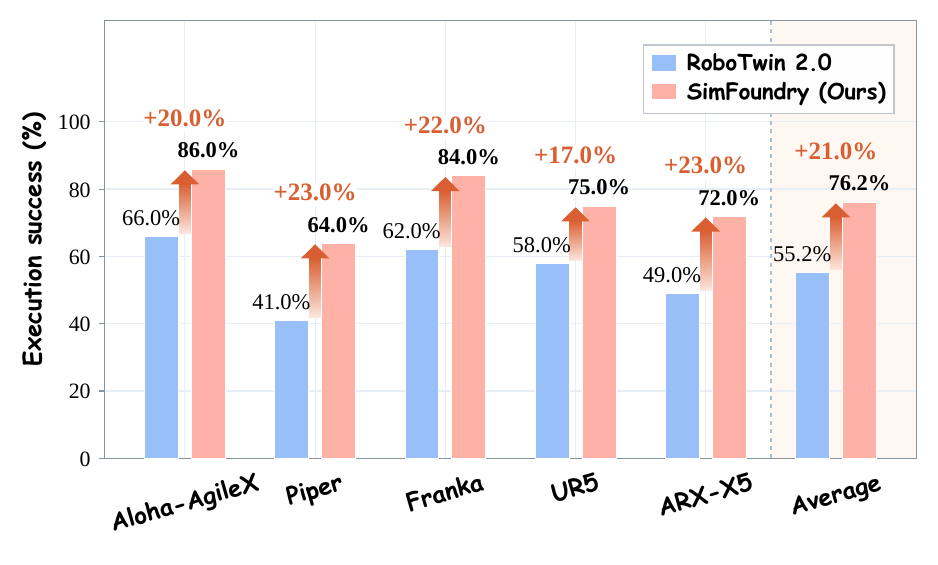}
\vspace{-0.6cm}
\caption{\textbf{Cross-embodiment execution success.} Bars show success rates over ten tasks. Arrows indicate gains over RoboTwin 2.0 in percentage points.}
\label{fig:cross_robot}
\end{figure}

\subsection{Ablation Study}

\noindent\textbf{Hierarchical Embodied Program Validation.}
To investigate the contributions of pre-execution static review and simulator-grounded failure diagnosis, we conduct an ablation study on RoboTwin 2.0 with combinations of refinement signals. All configurations execute programs in simulation but differ in the feedback used for program revision. Table~\ref{tab:ablation_combined} shows that combining multimodal review and execution feedback (MR + E) outperforms either feedback source alone across all three metrics. SimFoundry achieves an ASR of 75.2\%, a gain of 8.9 percentage points over execution feedback alone (E) and 5.5 percentage points over review feedback alone (R). It improves ASR@5 from 72.9\% and 76.1\% to 82.6\%, while reducing CR-Iter from 3.11 and 2.87 to 2.22, respectively. These results demonstrate the complementary roles of both feedback sources in addressing implementation errors and physical failures, improving program reliability and refinement efficiency.

\noindent\textbf{Cross-Embodiment Evaluation.}
To evaluate the cross-embodiment execution capability of SimFoundry, we compare the complete pipelines of SimFoundry and RoboTwin 2.0 on the same ten manipulation tasks across five robotic embodiments with different kinematic and gripper configurations. As shown in Fig.~\ref{fig:cross_robot}, SimFoundry improves execution success across all five embodiments, increasing the mean success rate from 55.2\% to 76.2\%, a gain of 21.0 percentage points. The largest improvements are observed on Piper and ARX-X5, where execution success increases from 41.0\% to 64.0\% and from 49.0\% to 72.0\%, respectively. These consistent improvements demonstrate the effectiveness of SimFoundry in generating physically executable trajectories across diverse robotic embodiments, supporting the utility of embodiment-aware program validation and robot-aware grasp adaptation.

% \noindent\textbf{Manipulation-Semantics Prediction.}
% To evaluate the semantic prediction architecture, we compare PointNet
% and PointNet++ with MLP and attention--MLP decoders under the same
% data split and training protocol. As shown in
% Table~\ref{tab:semantic_architecture_ablation}, PointNet++ with
% attention--MLP achieves the lowest CPE of 0.0223 and the highest
% ACS of 0.9732. These component-level results support the selected
% architecture for contact-position and semantic-axis prediction.

\begin{table}[t]
\centering
\caption{\textbf{Refinement time by stage.} We report mean wall-clock time in minutes across 52 tasks. Change is relative to RoboTwin 2.0 (RT2.0). Share denotes the percentage of SimFoundry’s total time spent on each stage. N/A indicates an absent stage.}
\label{tab:wallclock_breakdown}

\footnotesize
\setlength{\tabcolsep}{2.5pt}

\begin{tabularx}{\linewidth}{
    >{\raggedright\arraybackslash}X
    cccc
}
\toprule

\textbf{Stage}
& \textbf{RT2.0}
& \textbf{Ours}
& \textbf{Change (\%)}
& \textbf{Share (\%)} \\
\midrule

LM generation/revision
& 6.21 & 4.44 & $-$28.5 & 29.4 \\

Internal Reviewer rounds
& N/A & 3.13 & $-$ & 20.7 \\

Simulator execution
& 7.01 & 5.01 & $-$28.5 & 33.1 \\

Embodied diagnosis
& 4.23 & 2.54 & $-$40.0 & 16.8 \\

\midrule

\rowcolor{semPointNet}
\textbf{Total}
& \textbf{17.44}
& \textbf{15.12}
& \textbf{$-$13.3}
& \textbf{100.0} \\

\bottomrule
\end{tabularx}
\end{table}

\begin{table}[t]
\centering
\caption{\textbf{Refinement trace for Place Bread Basket.} Dashes indicate that no further simulator invocations were needed after task completion.}
\label{tab:bread_trace}

\small
\color{black}
\setlength{\tabcolsep}{3.5pt}

\begin{tabularx}{0.98\linewidth}{
    >{\centering\arraybackslash}p{0.22\columnwidth}
    >{\columncolor{traceBlue!30}\raggedright\arraybackslash}X
    >{\columncolor{traceOrange!30}\raggedright\arraybackslash}X}
\toprule

\cellcolor{traceGray}\textbf{Stage} &
\cellcolor{traceBlue}\textbf{SimFoundry (ours)} &
\cellcolor{traceOrange}\textbf{RoboTwin 2.0} \\
\midrule

Pre-simulation &
Reviewer corrects the invalid gripper configuration. &
No static review; the initial program is executed directly. \\

\addlinespace[4pt]

Execution 1 &
Grasp succeeds, but excessive release height causes failure. &
Grasp fails because of an insufficient gripper opening. \\

\addlinespace[4pt]

Execution 2 &
\cellcolor{traceBlue}
Executor feedback lowers the release pose; \textbf{task succeeds}. &
Grasp succeeds, but the release pose remains invalid. \\

\addlinespace[4pt]

Execution 3 &
\cellcolor{traceGray}\centering --- &
The arm collides with the basket rim during descent. \\

\addlinespace[4pt]

Execution 4 &
\cellcolor{traceGray}\centering --- &
\cellcolor{traceOrange}
A centered vertical descent yields \textbf{task success}. \\

\bottomrule
\end{tabularx}
\vspace{-0.2cm}
\end{table}

\begin{table}[t]
\centering
\caption{\textbf{Real-robot evaluation on Galbot G1.}
We report the number of successes in ten trials per training configuration. Sim and Real denote the numbers of simulated and real demonstrations, respectively.}
\label{tab:real_robot}

\begin{tabularx}{0.96\linewidth}{
    >{\raggedright\arraybackslash}X
    c c c c
}
\toprule

\textbf{Training data}
& \textbf{Sim}
& \textbf{Real}
& \textbf{Success}
& \textbf{Rate} \\
\midrule

Real-100
& N/A
& 100
& 6/10
& 60\% \\

\rowcolor{semPointNetPP}
Sim-2000
& 2000
& N/A
& 8/10
& 80\% \\

\rowcolor{semPointNet}
Sim-2000 + Real-100
& 2000
& 100
& 10/10
& \textbf{100\%} \\

Real-500
& N/A
& 500
& 10/10
& \textbf{100\%} \\

\bottomrule
\end{tabularx}
\vspace{-0.2cm}
\end{table}

\subsection{Further Analysis}

\noindent\textbf{Refinement Efficiency.}
To assess refinement efficiency, we compare the wall-clock time of SimFoundry and RoboTwin 2.0 at each refinement stage across 52 bimanual manipulation tasks. Table~\ref{tab:wallclock_breakdown} shows that SimFoundry reduces mean total refinement time by 13.3\%, from 17.44 to 15.12 minutes per task. Specifically, SimFoundry saves 2.00 minutes on simulator execution, 1.69 minutes on embodied diagnosis, and 1.77 minutes on LM generation and revision. The combined savings from simulator execution and embodied diagnosis alone exceed the 3.13 minutes spent on internal review. Thus, pre-execution static review effectively reduces overall refinement time despite introducing additional review overhead.

\noindent\textbf{Refinement Case Study.}
To examine how different feedback signals guide program revision, we compare the refinement traces for Place Bread Basket. As shown in Table~\ref{tab:bread_trace}, SimFoundry succeeds on its second execution, whereas RoboTwin 2.0 requires four executions. Specifically, the Reviewer corrects an invalid gripper configuration before execution, enabling a successful grasp on the first attempt. However, excessive release height causes a placement failure. Based on execution feedback from the Executor, the Generator lowers the release height and successfully completes the task. Thus, pre-execution static review and simulator-grounded failure diagnosis complement each other in resolving implementation errors and physical failures, respectively.

\noindent\textbf{Downstream Policy Evaluation.}
To assess whether SimFoundry can reduce the need for real demonstrations, we evaluate \texttt{pi05} on the Clean Desktop and Sweep Floor Garbage tasks using Galbot G1. Table~\ref{tab:real_robot} shows that mixed training matches the observed success rate of Real-500 while using 80\% fewer real demonstrations (100 vs. 500). Specifically, training with 100 real demonstrations yields 6 successes in 10 trials, while training with 2,000 simulated demonstrations yields 8. With both datasets, the policy succeeds in all 10 trials. These preliminary results suggest that simulated demonstrations can supplement real data, although the small test set and unequal training set sizes limit direct comparisons.

\section{Conclusion}

We present SimFoundry, a closed-loop framework for generating validated trajectories for bimanual manipulation. It constructs 3D assets with manipulation semantics from RGB images. A Generator--Reviewer--Executor loop refines task programs through pre-execution static review and simulator-grounded failure diagnosis. Across 52 tasks, SimFoundry raises the average task success rate from 64\% to 73\% while requiring 28.3\% fewer simulator invocations than RoboTwin 2.0. On ten tasks across five embodiments, mean execution success rises from 55.2\% to 76.2\%. Preliminary tests on Galbot G1 suggest that simulated demonstrations can supplement real data for policy learning. Larger real-robot studies should test this finding across tasks and policy models with matched training set sizes.

% \begin{thebibliography}{99}
% \providecommand{\url}[1]{#1}
% \csname url@samestyle\endcsname
% \providecommand{\newblock}{\relax}
% \providecommand{\bibinfo}[2]{#2}
% \providecommand{\BIBentrySTDinterwordspacing}{\spaceskip=0pt\relax}
% \providecommand{\BIBentryALTinterwordstretchfactor}{4}
% \providecommand{\BIBentryALTinterwordspacing}{\spaceskip=\fontdimen2\font plus
% \BIBentryALTinterwordstretchfactor\fontdimen3\font minus
%   \fontdimen4\font\relax}
% \providecommand{\BIBforeignlanguage}[2]{{%
% \expandafter\ifx\csname l@#1\endcsname\relax
% \typeout{** WARNING: IEEEtran.bst: No hyphenation pattern has been}%
% \typeout{** loaded for the language `#1'. Using the pattern for}%
% \typeout{** the default language instead.}%
% \else
% \language=\csname l@#1\endcsname
% \fi
% #2}}
% \providecommand{\BIBdecl}{\relax}
% \BIBdecl

\bibliographystyle{IEEEtran}
\bibliography{refs}


% ---------------------------------------------------------------------
% Appendix: starts on a new physical page after the shared references.
% Existing figure/table/equation numbering continues automatically.
% ---------------------------------------------------------------------
\appendix

\section{Prompt Templates and Language Resources}
\label{app:reproducibility}
\subsection{Prompt and Multimodal Input Interfaces}
\label{app:prompt_specifications}

To ensure reproducibility, SimFoundry instantiates the Generator,
Reviewer, and Executor using separate role-specific prompt templates.
The input channels are explicitly partitioned according to the stage of
the validation process. The Generator receives the task specification,
asset semantics, robot configuration, simulator APIs, and available
correction history. The Reviewer operates before simulator invocation and receives
program-level and configuration-level information. In B5 it also
receives the failure-interval image sequence from the preceding failed
simulator execution. No sequence is available before the first
execution; B3 and B4 omit this visual-history input. In contrast, the Executor is invoked only after program
execution and receives embodied observations, simulator states, and
execution logs. The Reviewer does not receive a rollout of the current unexecuted
program. In B5 it directly consumes the preceding failure-window
image sequence, which supplies historical evidence for reviewing the
revised program before its next simulator invocation.
The role of the Reviewer is model-based pre-execution inspection,
not deterministic static analysis.

Table~\ref{tab:prompt_interfaces} summarizes the input and output
interfaces of the three modules. Listings~\ref{lst:generator_prompt}--
\ref{lst:executor_prompt} provide the corresponding prompt templates.
Task-specific values enclosed by angle brackets are populated at
runtime. The complete environment API definitions and usage examples
are inserted verbatim into the Generator and Reviewer contexts.

\begin{table*}[!tp]
\centering
\caption{
\textbf{Role-specific prompt interfaces used by SimFoundry.}
The Reviewer inspects the current program before execution; B5 also
uses the preceding failed execution's failure-window image sequence.
The Executor diagnoses the program after its simulator execution using
visual and structured state evidence. The Reviewer does not directly inspect the current execution
trajectory before simulator invocation.
}
\label{tab:prompt_interfaces}

\footnotesize
\renewcommand{\arraystretch}{1.12}
\setlength{\tabcolsep}{5pt}

\begin{tabularx}{\textwidth}{@{}lZZZ@{}}
\specialrule{0.9pt}{0pt}{1.0pt}
\specialrule{0.4pt}{0pt}{3.0pt}

\textbf{Module}
&
\textbf{Task and Program Inputs}
&
\textbf{Embodied Inputs}
&
\textbf{Structured Output}
\\
\hline

Generator
&
Instruction, task goal, object list, manipulation semantics, robot
configuration, API documentation, previous program, and correction
history
&
None during initial generation; previous execution diagnosis is
included only through the correction history
&
A complete executable program version following the provided task-code
template
\\

Reviewer
&
Current program, task specification, asset semantics, robot
configuration, API definitions, and code-generation constraints
&
B5: failure-interval image sequence from the preceding failed simulator
execution; none before the first execution. B3/B4: no image input.
No rollout of the current unexecuted program is supplied
&
Review score, pass/revise decision, error category, affected program
region, diagnostic explanation, and suggested revision
\\

Executor
&
Current review-passed program, task description, task goal, step names,
API documentation, and completion predicate
&
Failure-associated RGB frame and preceding joint-state history when an
explicit runtime event is available; otherwise, the complete execution
video, together with execution logs, robot and object states,
collision/contact information, gripper state, and the predicate result
&
Execution status, failed step, failure type, expected and observed
outcomes, root cause, supporting evidence, and correction guidance
\\

\specialrule{0.4pt}{3.0pt}{1.0pt}
\specialrule{0.9pt}{0pt}{0pt}
\end{tabularx}

\end{table*}\paragraph{Multimodal Observation Construction.}
The visual evidence supplied to the Executor depends on the available
runtime signal. When the simulator emits an explicit failure event, the
Executor receives the failure-associated RGB frame together with the
preceding joint-state history and structured simulator logs. When no
explicit failure event is emitted, the complete execution video is
provided for trajectory-level diagnosis. In both cases, the visual
evidence is aligned with robot states, object-state transitions,
collision and contact information, gripper states, and the
completion-predicate result.

\paragraph{Feedback Integration.}
When the Reviewer returns \texttt{REVISE}, its structured report is
inserted into the internal review context without invoking the
simulator. When the Executor reports an execution failure, the failed
step, root cause, visual evidence, simulator-state evidence, and
suggested correction are appended to the outer correction history. The
Generator then receives the previous program and the accumulated
feedback, ensuring that each subsequent version constitutes a targeted
revision of the same evolving program. Reviewer outputs are therefore
used to correct program-level errors before execution, whereas Executor
outputs address reachability, contact, stability, collision, and
coordination failures observable only during embodied interaction.

\subsection{Complete Role-Specific Prompt Templates}
\label{app:prompt_templates}
\subsubsection{Generator Prompt}

The Generator converts the structured task context into an executable
program. Its environment context specifies the seven-dimensional pose
representation $[x,y,z,q_w,q_x,q_y,q_z]$, the world-coordinate
convention, functional-point access patterns, available simulator APIs,
and valid manipulation examples. During an outer correction cycle, the
current program and accumulated feedback are additionally supplied so
that the Generator revises the same evolving program rather than
sampling an unrelated candidate.

\begin{breakablelisting}{
Generator prompt template used for initial program generation and
feedback-conditioned revision.
}
\label{lst:generator_prompt}
\begin{lstlisting}[style=promptstyle]
ROLE
You are a robot-task program-generation agent. Generate a complete
Python implementation that executes the specified manipulation task
using only the provided simulator interfaces.

TASK CONTEXT
Task name: <TASK_NAME>
Task description: <TASK_DESCRIPTION>
Task goal: <TASK_GOAL>
Language instruction: <TASK_INSTRUCTION>
Task objects: <TASK_OBJECTS>
Manipulation-oriented asset semantics: <ASSET_SEMANTICS>
Robot configuration: <ROBOT_CONFIGURATION>

REVISION CONTEXT
Previous program: <PREVIOUS_PROGRAM_OR_NONE>
Reviewer feedback: <REVIEW_FEEDBACK_OR_NONE>
Executor feedback: <EXECUTION_FEEDBACK_OR_NONE>
Correction history: <CORRECTION_HISTORY>

ENVIRONMENT CONTEXT
<BASIC_ENVIRONMENT_INFORMATION>
<CODE_TEMPLATE>
<AVAILABLE_ENV_FUNCTIONS>
<FUNCTION_USAGE_EXAMPLES>

GENERATION REQUIREMENTS
1. Return a complete implementation of play_once().
2. Use only actors, poses, functions, and APIs provided in the context.
3. Treat each pose as [x, y, z, qw, qx, qy, qz].
4. Respect the world-coordinate convention:
   +x is right, +y is forward, and +z is upward.
5. Use actor.get_functional_point() when a functional point is
   specified; do not manually replace a provided functional-point pose.
6. Ensure every actor argument is an Actor object and every arm_tag is
   either ArmTag("left") or ArmTag("right").
7. Select arm assignments according to object location, reachability,
   and the task specification.
8. Use only valid argument names and types from AVAILABLE_ENV_FUNCTIONS.
9. Preserve correct operations from the previous program and revise
   only the portions implicated by the supplied feedback.
10. Do not modify simulator physics, task predicates, or environment
    parameters.
11. Include safe lifting or retreat motions when required to avoid
    unintended object contact after grasping or releasing.
12. Coordinate both arms explicitly when simultaneous execution is
    required.

OUTPUT FORMAT
Return only the complete executable Python program. Do not include
explanatory prose outside the program.
\end{lstlisting}
\end{breakablelisting}

\subsubsection{Reviewer Prompt}

The B5 Reviewer receives the failure-interval image sequence from the
preceding failed execution, together with the current program and task
context. Before the first execution this sequence is absent; B3 and B4
omit it. It checks whether the
program is syntactically valid, consistent with the documented API,
compatible with the supplied assets and robot, and logically capable of
executing the task. The Reviewer returns structured feedback rather
than rewriting the complete code; the Generator remains responsible for
producing every revised program version. A program is released for
execution only when its review score exceeds $\gamma=0.6$ and no
critical issue remains.

\begin{breakablelisting}{
Pre-execution Reviewer prompt template. B5 uses the preceding
failure-window image sequence; B3 and B4 omit that visual input.
The current program has not yet been executed.
}
\label{lst:reviewer_prompt}
\begin{lstlisting}[style=promptstyle]
ROLE
You are a pre-execution robotics program Reviewer. Evaluate the
candidate program using the task specification, asset context,
robot configuration, and documented simulator APIs. In B5, also use
the preceding failed execution's failure-window image sequence.
Distinguish the earlier executed program from the current revised
program. Do not treat previous observations as execution results of
the current program, which has not yet been executed.

INPUT
Task name: <TASK_NAME>
Task description: <TASK_DESCRIPTION>
Task goal: <TASK_GOAL>
Task instruction: <TASK_INSTRUCTION>
Task objects and semantics: <ASSET_SEMANTICS>
Robot configuration: <ROBOT_CONFIGURATION>
Candidate program: <CURRENT_PROGRAM>
Available APIs: <AVAILABLE_ENV_FUNCTIONS>
Environment conventions: <BASIC_ENVIRONMENT_INFORMATION>
B5 visual history: <PREVIOUS_FAILURE_INTERVAL_IMAGE_SEQUENCE_OR_NONE>
B3/B4 visual history: NONE

REVIEW CRITERIA
1. Syntax, imports, variable definitions, and scope.
2. API names, function signatures, parameter types, and required
   arguments.
3. Valid use of Actor objects, Pose objects, and functional points.
4. Correct left/right arm assignment and dual-arm synchronization.
5. Logical ordering of grasping, lifting, transporting, placing,
   releasing, and retreating operations.
6. Target-pose validity, coordinate-frame consistency, and parameter
   ranges.
7. Potentially unsafe or evidently infeasible operations detectable
   before executing the current program. In B5, use the previous
   failure-window images to check whether the proposed revision
   addresses the observed failure; do not assume it already succeeded.
8. Consistency between the code and the task-completion objective.

SCORING
Assign a review score in [0, 1].
PASS only if REVIEW_SCORE > 0.6 and no critical issue remains.
Otherwise return REVISE.

OUTPUT FORMAT
REVIEW_SCORE: <value in [0,1]>
DECISION: <PASS or REVISE>

CRITICAL_ISSUES:
- ERROR_CATEGORY: <syntax/API/object-reference/logic/arm/pose/safety>
  AFFECTED_REGION: <function, statement, or line>
  DIAGNOSTIC_EXPLANATION: <why the program is invalid>
  SUGGESTED_REVISION: <specific minimal correction>

MINOR_ISSUES:
- ERROR_CATEGORY: <category or NONE>
  AFFECTED_REGION: <region or NONE>
  DIAGNOSTIC_EXPLANATION: <explanation or NONE>
  SUGGESTED_REVISION: <recommendation or NONE>

Do not return a rewritten full program. Return only the structured
review report.
\end{lstlisting}
\end{breakablelisting}

% Early float declarations for the language-resource discussion in A.3.
\begin{figure*}[!tp]
\centering

\begin{minipage}[t]{0.47\textwidth}
    \centering
    \includegraphics[
        width=0.78\linewidth
    ]{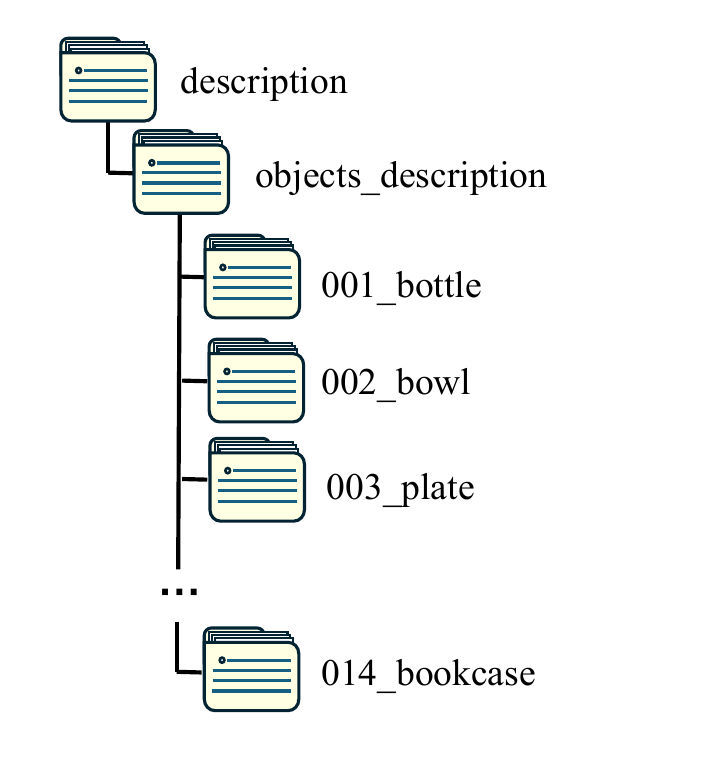}

    \vspace{2pt}
    \textbf{(a) Object-description repository}
\end{minipage}
\hfill
\begin{minipage}[t]{0.47\textwidth}
    \centering
    \includegraphics[
        width=0.78\linewidth
    ]{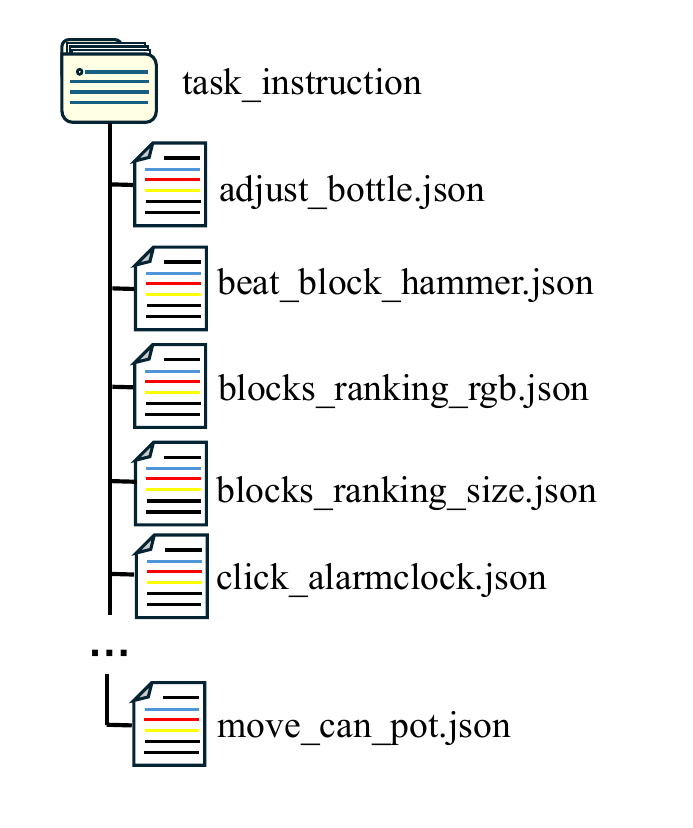}

    \vspace{2pt}
    \textbf{(b) Task-instruction repository}
\end{minipage}

\caption{
\textbf{Organization of the language resources used to construct the
SimFoundry prompt context.}
\textbf{(a)} Object-level textual descriptions are stored by asset
identifier under \texttt{description/objects\_description}.
\textbf{(b)} Task-level language specifications are stored as
task-specific JSON files under \texttt{task\_instruction}. The two
repositories are maintained separately and combined with geometric
asset semantics, robot configuration, and simulator interfaces during
runtime context construction.
}
\label{fig:language_resource_structure}
\end{figure*}
\begin{table*}[!tp]
\centering
\caption{
\textbf{Schema and example of an object-level textual description
record.}
The bottle asset contains one canonical category description, twelve
descriptions in the seen-language pool, and three descriptions in the
unseen-language pool. The language variants modify lexical and visual
attributes while preserving the underlying object identity.
}
\label{tab:asset_description_example}

\footnotesize
\renewcommand{\arraystretch}{1.14}
\setlength{\tabcolsep}{5pt}

\begin{tabularx}{\textwidth}{
@{}
>{\raggedright\arraybackslash}p{0.16\textwidth}
>{\raggedright\arraybackslash}p{0.22\textwidth}
>{\raggedright\arraybackslash}Z
@{}
}
\specialrule{0.9pt}{0pt}{1.0pt}
\specialrule{0.4pt}{0pt}{3.0pt}

\textbf{Field}
&
\textbf{Role}
&
\textbf{Bottle-asset value}
\\
\hline

\texttt{raw\_description}
&
Canonical object-level textual label
&
\texttt{bottle}
\\

\texttt{seen}
&
Descriptions assigned to the seen-language pool
&
``green bottle'';
``light green drink bottle'';
``bottle with green screw cap'';
``handheld light green bottle'';
``curved plastic bottle with cap'';
``green bottle with textured cap'';
``smooth bottle with printed label'';
``green bottle with glossy surface'';
``plastic bottle for holding liquid'';
``green cylindrical plastic container'';
``green bottle with grip-friendly cap''; and
``light green bottle with printed text''
\\

\texttt{unseen}
&
Descriptions reserved for the unseen-language pool
&
``medium green plastic bottle'';
``plastic bottle with tapered body''; and
``medium-sized green cylindrical bottle''
\\

\specialrule{0.4pt}{3.0pt}{1.0pt}
\specialrule{0.9pt}{0pt}{0pt}
\end{tabularx}

\end{table*}
\subsubsection{Executor-Diagnosis Prompt}

The Executor analyzes the first review-passed program after simulator
execution. Its multimodal input combines selected visual observations
with structured simulator feedback. For every observed stage, the
Executor compares the expected state implied by the program with the
actual scene and identifies the earliest meaningful divergence~\cite{li2026latent,li2026unifiedad}. The
resulting failure report is inserted into the correction history used by
the Generator in the next outer cycle.

\begin{breakablelisting}{
Executor-diagnosis prompt template for multimodal analysis of a
simulator execution.
}
\label{lst:executor_prompt}
\begin{lstlisting}[style=promptstyle]
ROLE
You are an embodied robot-execution diagnosis agent. Analyze whether
the review-passed program executed successfully and identify physically
grounded failures that cannot be established through static code review.

TASK CONTEXT
Task name: <TASK_NAME>
Task description: <TASK_DESCRIPTION>
Task goal: <TASK_GOAL>
Task instruction: <TASK_INSTRUCTION>
Completion predicate: <COMPLETION_PREDICATE>
Current program: <CURRENT_PROGRAM>
Available APIs: <AVAILABLE_ENV_FUNCTIONS>

EXECUTION EVIDENCE
Observed step names: <STEP_NAMES>
Visual observations: <FAILURE_FRAME_OR_EXECUTION_VIDEO>
Historical joint states: <JOINT_STATE_HISTORY>
Execution logs: <EXECUTION_LOGS>
Robot and end-effector states: <ROBOT_STATES>
Object-state transitions: <OBJECT_STATES>
Gripper and contact states: <GRIPPER_CONTACT_STATES>
Collision information: <COLLISION_INFORMATION>
Completion-predicate result: <PREDICATE_RESULT>

ANALYSIS PROCEDURE
1. For each observed step, infer the expected outcome from the current
   program and compare it with the actual visual and simulator state.
2. Determine whether grasping, lifting, transport, placement, release,
   retreat, and dual-arm synchronization occurred as intended.
3. Identify the earliest step at which the actual execution diverged
   from the expected state.
4. Classify the primary failure as reachability, grasp instability,
   collision, incorrect pose or orientation, premature release,
   environmental interference, arm interference, or predicate failure.
5. Cite concrete evidence from frames, state values, contact events, or
   execution logs.
6. Recommend the smallest program-level correction that addresses the
   diagnosed failure.
7. Do not suggest modifications to simulator physics, task definitions,
   or the completion predicate.

OUTPUT FORMAT
OVERALL_STATUS: <SUCCESS/PARTIAL_FAILURE/COMPLETE_FAILURE>
CONFIDENCE: <HIGH/MEDIUM/LOW>
FAILED_STEP: <step name or NONE>
FAILURE_TYPE: <category or NONE>
OBSERVED_OUTCOME: <actual execution state>
EXPECTED_OUTCOME: <state expected from the program>
ROOT_CAUSE: <primary physical or program-level cause>
EVIDENCE: <frames, state values, contacts, collisions, or logs>
SUGGESTED_CORRECTION: <specific minimal program revision or NONE>
VERIFICATION: <how the next execution should verify the correction>
\end{lstlisting}
\end{breakablelisting}

\subsection{Asset Descriptions and Task Instructions}
\label{app:language_resources}

SimFoundry maintains object-level textual descriptions and task-level
language instructions in two separate repositories. As illustrated in
Figure~\ref{fig:language_resource_structure}, the object-description
repository is organized by asset identifier under
\texttt{description/objects\_description}, whereas the
task-instruction repository stores one JSON specification for each
manipulation task under \texttt{task\_instruction}. This separation
allows the same object description to be reused across multiple tasks
without duplicating its language annotations in every task file.

Each object-level description record contains three fields:
\texttt{raw\_description}, \texttt{seen}, and \texttt{unseen}.
The \texttt{raw\_description} field provides the canonical textual
category of the asset and should not be confused with the raw RGB
observations used for asset reconstruction. The \texttt{seen} and
\texttt{unseen} fields contain two disjoint sets of semantically
compatible object descriptions. We preserve this split when
constructing language contexts, allowing lexical variation to be
evaluated while keeping the underlying object identity, geometry, and
task objective unchanged~\cite{shi2026correct,shi2026evaluating}.

For example, the description record associated with the bottle asset
contains the canonical label \texttt{bottle}, twelve descriptions in
the seen-language pool, and three descriptions in the unseen-language
pool. The variants describe visual attributes such as color, shape,
surface appearance, cap structure, and object function while retaining
the same object identity. Table~\ref{tab:asset_description_example}
shows the complete bottle record used in the asset-description
repository.

The task-instruction repository is organized independently from the
object-description repository. Each task file, such as
\texttt{adjust\_bottle.json},
\texttt{beat\_block\_hammer.json}, or
\texttt{move\_can\_pot.json}, defines the language specification
associated with that benchmark task. During runtime context
construction, the selected task instruction is combined with the
corresponding object-level descriptions, manipulation-oriented
geometric semantics, robot configuration, and simulator API
documentation. The resulting structured context is then provided to
the Generator and Reviewer.

The textual object descriptions serve a different role from the
point-cloud semantic representation introduced in
Appendix~\ref{app:semantic_architecture}. The former provides lexical
and visual-language grounding for object references~\cite{shi2026culture,shi2025fashionpose}, whereas the latter
encodes task-relevant contact positions and orientation information.
Both sources are retained in the program-generation context rather than
being treated as interchangeable representations.

\section{End-to-End Validation Procedure}
\label{app:validation_procedure}
Algorithm~\ref{alg:simfoundry_validation} gives the complete procedure.
For B5, $\mathcal{V}^{\mathrm{fail}}$ stores the failure-interval image
sequence from the preceding simulator execution. It is initially empty
and remains unchanged during internal review. The completion predicate
is fixed externally, the review gate requires
both a score above 0.6 and no critical issue, and each simulator invocation
increments CR-Iter exactly once. No additional program is generated after
the final unsuccessful internal review.

\begin{breakablealgorithm}
\caption{SimFoundry End-to-End Program Validation}
\label{alg:simfoundry_validation}

\noindent\textbf{Input}: Task instruction $\ell$, task objects $\mathcal{O}$,
robot configuration $\rho$, completion predicate $\psi$, RGB
observations $\mathcal{I}$, and simulator API documentation
$\mathcal{D}_{\mathrm{api}}$\\
\textbf{Parameters}: Maximum internal review rounds
$M_{\mathrm{rev}}=5$, Reviewer threshold $\gamma=0.6$, and maximum
outer correction cycles $N_{\max}=5$\\
\textbf{Output}: Validated trajectory $\tau^{\star}$, termination
status, and the number of simulator-involving correction cycles
$\mathrm{CR\mbox{-}Iter}$

\begin{algorithmic}[1]

\STATE $\mathcal{A} \gets
\operatorname{BuildAssets}(\mathcal{I},\mathcal{O})$

\STATE $q \gets
\operatorname{InitializeContext}
(\ell,\mathcal{A},\rho,\psi,\mathcal{D}_{\mathrm{api}})$

\STATE $\mathrm{CR\mbox{-}Iter} \gets 0$
\STATE $\mathcal{V}^{\mathrm{fail}} \gets \varnothing$

\FOR{$j=1$ \TO $N_{\max}$}

    \STATE $c \gets G_{\theta}(q)$
    \STATE $\mathrm{review\_passed} \gets \textsc{false}$

    \FOR{$m=1$ \TO $M_{\mathrm{rev}}$}

        \STATE $(s^{\mathrm{rev}},f^{\mathrm{rev}})
        \gets R(c,q,\mathcal{V}^{\mathrm{fail}})$

        \IF{$s^{\mathrm{rev}}>\gamma$ \AND
            $\operatorname{CriticalIssues}(f^{\mathrm{rev}})=\varnothing$}
            \STATE $\bar{c}_{j}\gets c$
            \STATE $\mathrm{review\_passed}\gets\textsc{true}$
            \STATE \textbf{break}
        \ENDIF

        \IF{$m<M_{\mathrm{rev}}$}
            \STATE $q^{\mathrm{rev}}\gets
            U_{\mathrm{rev}}(q,c,f^{\mathrm{rev}})$
            \STATE $c\gets G_{\theta}(q^{\mathrm{rev}})$
        \ENDIF

    \ENDFOR

    \IF{$\mathrm{review\_passed}=\textsc{false}$}
        \STATE \textbf{return}
        $(\varnothing,
        \texttt{REVIEW\_EXHAUSTED},
        \mathrm{CR\mbox{-}Iter})$
    \ENDIF

    \STATE $\omega_j\sim p_{\Omega}$

    \STATE $\tau_j\gets
    E(\bar{c}_{j},\mathcal{A},\rho,\omega_j)$

    \STATE $\mathrm{CR\mbox{-}Iter}
    \gets\mathrm{CR\mbox{-}Iter}+1$

    \IF{$\tau_j\in\mathcal{P}_{\rho}
    \ \AND\ \psi(\tau_j)=1$}
        \STATE $\tau^{\star}\gets\tau_j$
        \STATE \textbf{return}
        $(\tau^{\star},
        \texttt{SUCCESS},
        \mathrm{CR\mbox{-}Iter})$
    \ENDIF

    \STATE $f^{\mathrm{exec}}_j
    \gets F_{\mathrm{exec}}(\tau_j)$

    \STATE $\mathcal{V}^{\mathrm{fail}}\gets
    \operatorname{FailureIntervalImages}(\tau_j)$

    \STATE $q\gets
    U_{\mathrm{exec}}
    (q,\bar{c}_{j},f^{\mathrm{exec}}_j)$

\ENDFOR

\STATE \textbf{return}
$(\varnothing,
\texttt{OUTER\_EXHAUSTED},
\mathrm{CR\mbox{-}Iter})$

\end{algorithmic}
\end{breakablealgorithm}

\section{Manipulation-Semantics Prediction}
\begin{figure}[t]
    \centering
    \includegraphics[width=0.9\linewidth]
    {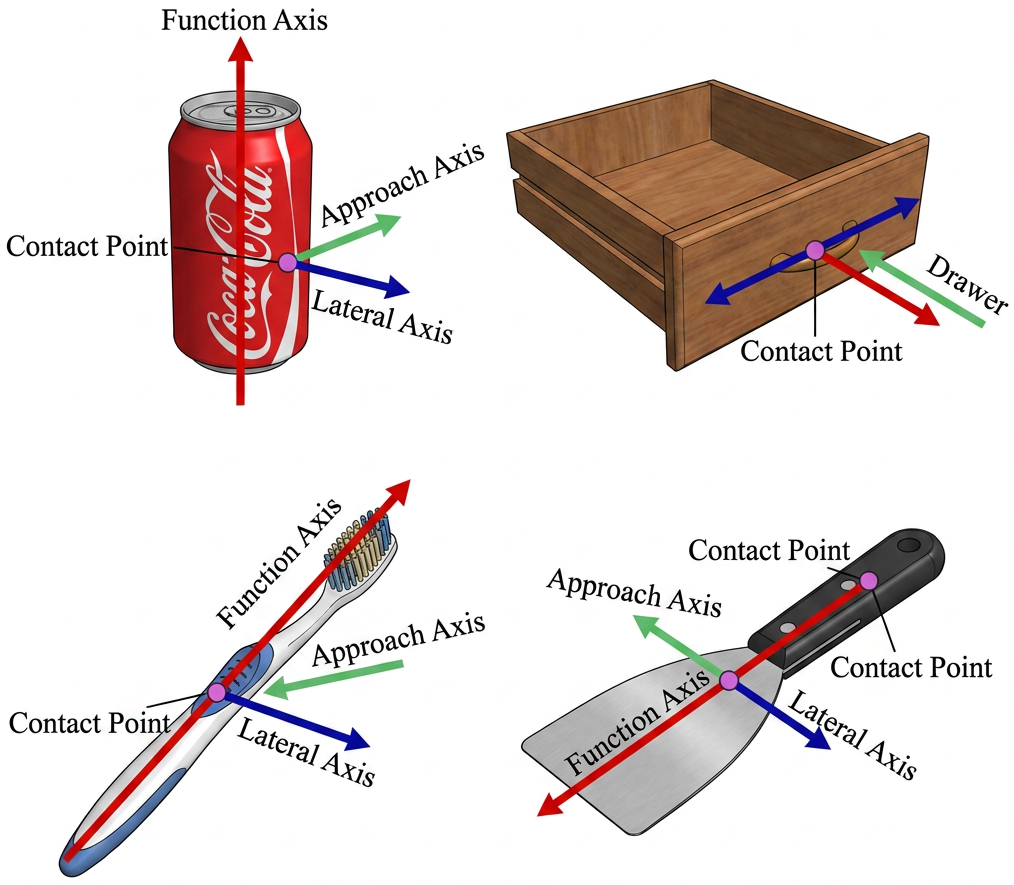}
    \caption{\textbf{Manipulation-oriented semantic annotations of digital assets.}
Red, green, and blue arrows denote functional, approach, and lateral axes, respectively; purple markers indicate semantic contact points. These annotations provide geometric context for program generation and robot-aware grasp adaptation.}
    \label{fig:semantics}
\end{figure}

Figure~\ref{fig:semantics} illustrates the manipulation-oriented
semantic annotations used in the asset-preparation pipeline.

\subsection{Architecture}
\label{app:semantic_architecture}
The network predicts the learned semantic subset in
Eq.~\eqref{eq:semantic_prediction_target} from six-dimensional per-point
features. Additional attributes in the complete asset-semantic record
are supplied separately by the asset-preparation pipeline.

\begin{figure*}[!tp]
    \centering
    \includegraphics[
        width=0.98\textwidth
    ]{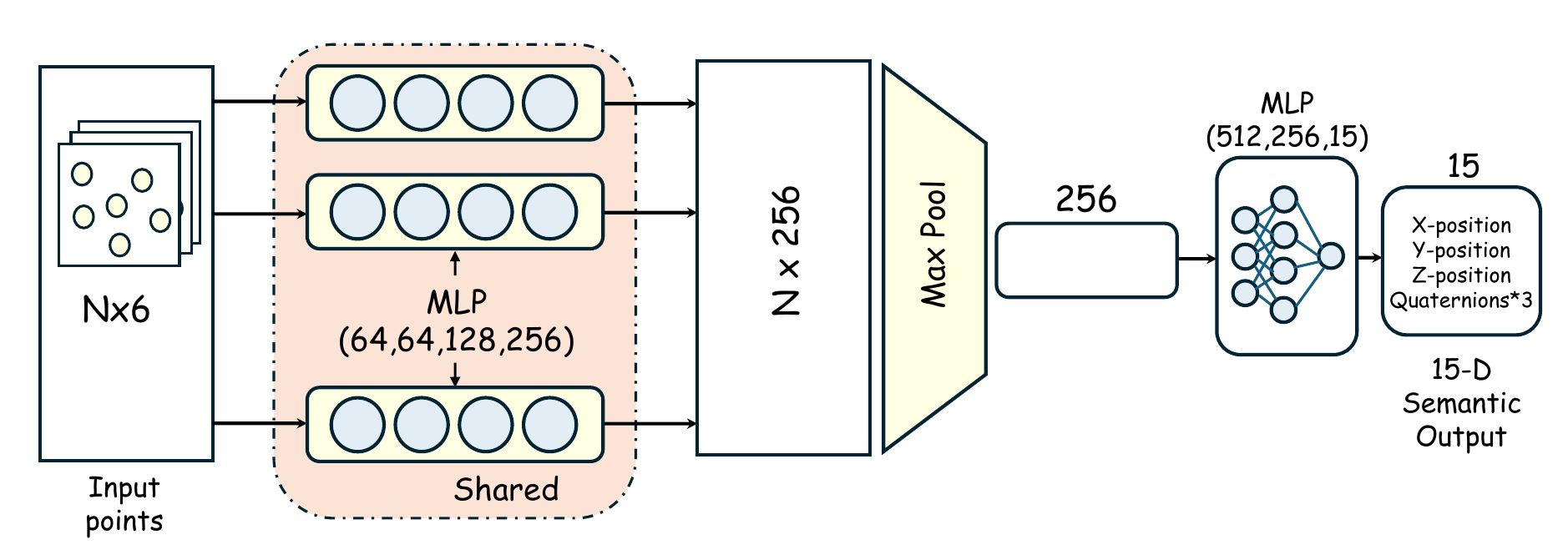}
\caption{
\textbf{PointNet--MLP configuration for predicting the learned subset
of manipulation semantics.}
The network maps an $N\times6$ input point set to a 15-dimensional
vector comprising one three-dimensional semantic contact position and
three four-dimensional orientation quaternions. Additional attributes
in the complete asset-semantic record are supplied separately by the
asset-preparation pipeline.
}
    \label{fig:semantic_prediction_architecture}
\end{figure*}Figure~\ref{fig:semantic_prediction_architecture} illustrates the
PointNet--MLP configuration. A shared point-wise MLP with dimensions
$(64,64,128,256)$ converts the input point set into
$N$ point features of dimension 256. Global max pooling aggregates
these features into a 256-dimensional object representation, which is
subsequently decoded by an MLP with dimensions $(512,256,15)$.

\paragraph{Encoder Variants.}
We consider PointNet~\cite{qi2017pointnet} and
PointNet++~\cite{qi2017pointnetpp} as two alternative point-cloud
encoders. Their standard internal architectures are retained without
modification. Both encoders produce a sequence of 256-dimensional
latent point features,

\begin{equation}
    \mathbf{H}
    =
    E(\mathbf{P})
    \in
    \mathbb{R}^{N_{e}\times256},
\end{equation}

where $N_{e}=N$ for the PointNet encoder, while $N_{e}$ denotes the
number of retained point features produced by PointNet++ after its
hierarchical set-abstraction operations. This common feature dimension
allows either encoder to be paired with either of the two aggregation
heads described below.

\paragraph{Max-Pooling MLP Decoder.}
The MLP decoder follows the architecture illustrated in
Figure~\ref{fig:semantic_prediction_architecture}. It performs
channel-wise global max pooling over the latent point sequence,

\begin{equation}
    \mathbf{h}_{\mathrm{pool}}
    =
    \operatorname{MaxPool}(\mathbf{H})
    \in
    \mathbb{R}^{256},
\end{equation}

and applies the output MLP:

\begin{equation}
\begin{aligned}
    \hat{\mathbf{s}}_{\mathrm{MLP}}
    &=
    f_{\mathrm{MLP}}
    \left(
        \mathbf{h}_{\mathrm{pool}}
    \right),\\
    f_{\mathrm{MLP}}
    &: 256\rightarrow512\rightarrow256\rightarrow15 .
\end{aligned}
\end{equation}

This decoder summarizes the point features through a fixed global
pooling operation before semantic prediction.

\paragraph{Attention--MLP Decoder.}
The attention-based decoder replaces global max pooling with a
learnable-token aggregation mechanism. Specifically, a learnable vector
$\mathbf{z}_{0}\in\mathbb{R}^{1\times256}$ is prepended to the latent
point sequence:

\begin{equation}
    \mathbf{Z}^{(0)}
    =
    [\mathbf{z}_{0};\mathbf{H}]
    \in
    \mathbb{R}^{(N_{e}+1)\times256}.
\end{equation}

The resulting sequence is processed by one self-attention layer:

\begin{equation}
    \mathbf{Z}^{(1)}
    =
    \operatorname{SelfAttn}
    \left(
        \mathbf{Z}^{(0)}
    \right).
\end{equation}

The first output vector, corresponding to the updated learnable token,
is then used as the global semantic representation:

\begin{equation}
    \mathbf{h}_{\mathrm{attn}}
    =
    \mathbf{Z}^{(1)}_{0}
    \in
    \mathbb{R}^{256}.
\end{equation}

The same output MLP used by the max-pooling decoder predicts the final
semantic vector:

\begin{equation}
    \hat{\mathbf{s}}_{\mathrm{attn}}
    =
    f_{\mathrm{MLP}}
    \left(
        \mathbf{h}_{\mathrm{attn}}
    \right)
    \in
    \mathbb{R}^{15}.
\end{equation}

Unlike global max pooling, the learnable token aggregates information
through content-dependent interactions with the complete point-feature
sequence. The output head and its dimensions remain unchanged, ensuring
that the comparison isolates the effect of the aggregation mechanism.

All four encoder--decoder combinations share the 256-dimensional latent
feature size and the $(512,256,15)$ output MLP. Their quantitative
comparison is reported in Table~\ref{tab:semantic_architecture_ablation}.

\subsection{Training and Evaluation}
\label{app:semantic_ablation}
All configurations use the same dataset partition, preprocessing,
optimization schedule, semantic targets, and prediction head, differing
only in the encoder and aggregation mechanism.
\paragraph{Training Protocol.}
All four encoder--decoder configurations are trained using an identical
optimization protocol to ensure a controlled architectural comparison.
We use AdamW with an initial learning rate of
$3\times10^{-3}$ and optimize each model for 400 epochs. The learning
rate is adjusted using a cosine-annealing schedule over the complete
training process. The batch size is fixed to 32 for all configurations.

We do not impose an additional fixed global point count during mesh
preprocessing. Instead, each object retains the native number of points
produced by the mesh-to-PLY conversion pipeline. The input is therefore
represented as
$\mathbf{P}\in\mathbb{R}^{N\times6}$, where $N$ denotes the native
point count of the corresponding object and each point is represented
by a six-dimensional feature vector. The shared point-wise MLP applies
the same transformation independently to every input point before
global or attention-based aggregation.

All 15 output dimensions are jointly supervised using mean squared
error. For a predicted semantic vector
$\hat{\mathbf{s}}_{i}\in\mathbb{R}^{15}$ and its corresponding
ground-truth target
$\mathbf{s}_{i}\in\mathbb{R}^{15}$, the training objective is

\begin{equation}
    \mathcal{L}_{\mathrm{MSE}}
    =
    \frac{1}{15B}
    \sum_{i=1}^{B}
    \left\|
        \hat{\mathbf{s}}_{i}
        -
        \mathbf{s}_{i}
    \right\|_{2}^{2},
    \label{eq:semantic_mse_loss}
\end{equation}

where $B$ denotes the batch size. No configuration-specific
optimization hyperparameters are introduced in the ablation.

\begin{table}[!htbp]
\centering
\caption{
\textbf{Training protocol for manipulation-semantics prediction.}
All encoder--decoder configurations are optimized using AdamW for
400 epochs with an initial learning rate of $3\times10^{-3}$ and a
cosine-annealing schedule. Each object retains the native point count
produced by mesh-to-PLY conversion, and all 15 output dimensions are
jointly supervised using mean squared error.
}
\label{tab:semantic_training_protocol}

\footnotesize
\renewcommand{\arraystretch}{1.12}
\setlength{\tabcolsep}{4.5pt}

\begin{tabularx}{\columnwidth}{
@{}
>{\raggedright\arraybackslash}p{0.42\columnwidth}
>{\raggedright\arraybackslash}X
@{}
}
\specialrule{0.9pt}{0pt}{1.0pt}
\specialrule{0.4pt}{0pt}{3.0pt}

\textbf{Training setting}
&
\textbf{Value}
\\
\hline

Optimizer
&
AdamW
\\

Initial learning rate
&
$3\times10^{-3}$
\\

Learning-rate scheduler
&
Cosine annealing over the complete 400-epoch training schedule
\\

Training epochs
&
400
\\

Batch size
&
32
\\

Input representation
&
Point set $\mathbf{P}\in\mathbb{R}^{N\times6}$
\\

Number of input points
&
Native point count produced by mesh-to-PLY conversion; no additional
fixed global resampling count is imposed
\\

Dataset partition
&
Identical fixed partition for all encoder--decoder configurations
\\

Latent feature dimension
&
256
\\

Attention layers
&
One self-attention layer for the attention--MLP decoder
\\

Output dimension
&
15: one three-dimensional contact position and three
four-dimensional orientation quaternions
\\

Output MLP
&
$256\rightarrow512\rightarrow256\rightarrow15$
\\

Training objective
&
Mean squared error over the complete 15-dimensional network target
\\

Controlled variables
&
Data preprocessing, dataset partition, optimization schedule, batch
size, semantic target, and prediction head
\\

\specialrule{0.4pt}{3.0pt}{1.0pt}
\specialrule{0.9pt}{0pt}{0pt}
\end{tabularx}

\end{table}

\paragraph{Evaluation Metrics.}
Under the shared training protocol summarized in
Table~\ref{tab:semantic_training_protocol}, we evaluate all four
encoder--decoder configurations using Contact-Point Error and Mean Axis
Cosine Similarity.

Let $N_{\mathrm{test}}$ denote the number of test samples.
Contact-Point Error (CPE) measures the mean Euclidean distance between
the predicted and ground-truth semantic contact positions:

\begin{equation}
    \operatorname{CPE}
    =
    \frac{1}{N_{\mathrm{test}}}
    \sum_{i=1}^{N_{\mathrm{test}}}
    \left\|
        \hat{\mathbf{p}}_{i}^{c}
        -
        \mathbf{p}_{i}^{c}
    \right\|_{2}.
    \label{eq:contact_point_error}
\end{equation}

For each semantic orientation
$k\in\{f,a,l\}$, the predicted quaternion is normalized and converted
into a rotation matrix. The associated semantic direction is obtained
as

\begin{equation}
    \hat{\mathbf{a}}_{i}^{k}
    =
    R\!\left(
        \frac{
            \hat{\mathbf{q}}_{i}^{k}
        }{
            \left\|
                \hat{\mathbf{q}}_{i}^{k}
            \right\|_{2}
        }
    \right)
    \mathbf{e}_{k},
    \label{eq:quaternion_to_axis}
\end{equation}

where $\mathbf{e}_{k}$ denotes the canonical reference direction
associated with semantic orientation $k$. Mean Axis Cosine Similarity
(ACS) is computed as

\begin{equation}
    \operatorname{ACS}
    =
    \frac{1}{3N_{\mathrm{test}}}
    \sum_{i=1}^{N_{\mathrm{test}}}
    \sum_{k\in\{f,a,l\}}
    \frac{
        \hat{\mathbf{a}}_{i}^{k\top}
        \mathbf{a}_{i}^{k}
    }{
        \left\|
            \hat{\mathbf{a}}_{i}^{k}
        \right\|_{2}
        \left\|
            \mathbf{a}_{i}^{k}
        \right\|_{2}
    }.
    \label{eq:axis_cosine_similarity}
\end{equation}

A lower CPE indicates more accurate contact-position prediction,
whereas a higher ACS indicates stronger alignment between the predicted
and ground-truth semantic orientations.

\noindent\textbf{Manipulation-Semantics Prediction.}
To evaluate the semantic prediction architecture, we compare PointNet
and PointNet++ with MLP and attention--MLP decoders under the same
data split and training protocol. As shown in
Table~\ref{tab:semantic_architecture_ablation}, PointNet++ with
attention--MLP achieves the lowest CPE of 0.02232 and the highest
ACS of 0.9732. These component-level results support the selected
architecture for contact-position and semantic-axis prediction.

\begin{table}[t]
\centering
\caption{Semantic prediction encoder--decoder ablation. CPE measures
contact-position error and ACS averages semantic-axis cosine similarity.}
\label{tab:semantic_architecture_ablation}
\footnotesize
\renewcommand{\arraystretch}{1.12}
\setlength{\tabcolsep}{3.5pt}
\begin{tabular}{llcc}
\specialrule{0.9pt}{0pt}{1.0pt}
\specialrule{0.4pt}{0pt}{3.0pt}
\textbf{Encoder} & \textbf{Decoder} & \textbf{CPE $\downarrow$} & \textbf{ACS $\uparrow$} \\
\hline
PointNet & MLP & 0.03870 & 0.6460 \\
PointNet & Attn + MLP & 0.03315 & 0.8700 \\
PointNet++ & MLP & \underline{0.02777} & \underline{0.9124} \\
PointNet++ & Attn + MLP & \textbf{0.02232} & \textbf{0.9732} \\
\specialrule{0.4pt}{3.0pt}{1.0pt}
\specialrule{0.9pt}{0pt}{0pt}
\end{tabular}
\end{table}

\section{Implementation Details}
\label{app:implementation_details}
\subsection{Software, Hardware, and Model Configuration}
\begin{table*}[!tp]
\centering
\caption{
\textbf{Implementation configuration of SimFoundry.}
The Generator uses GPT-5.6; the Reviewer and Executor use
RoboBrain2.5-7B. Each role has its own prompt, and inference uses
the decoding settings provided by the corresponding API.
}
\label{tab:implementation_configuration}

\footnotesize
\renewcommand{\arraystretch}{1.12}
\setlength{\tabcolsep}{5pt}

\begin{tabularx}{\textwidth}{
@{}
>{\raggedright\arraybackslash}p{0.19\textwidth}
>{\raggedright\arraybackslash}p{0.22\textwidth}
Z
@{}
}
\specialrule{0.9pt}{0pt}{1.0pt}
\specialrule{0.4pt}{0pt}{3.0pt}

\textbf{Category}
&
\textbf{Configuration}
&
\textbf{Setting}
\\
\hline

Software
&
Simulation environment
&
RoboTwin~2.0 task environments with SAPIEN-based physics simulation
\\

Software
&
Operating system
&
Ubuntu~22.04
\\

Software
&
Python
&
Python~3.10
\\

Software
&
CUDA
&
CUDA~12.7
\\

Hardware
&
GPU
&
$4\times$ NVIDIA GeForce RTX~4090 GPUs, each with 24\,GB GDDR6X memory
\\
\hline

Model
&
Generator
&
Frozen GPT-5.6 with the Generator-specific prompt
\\

Model
&
Reviewer
&
Frozen RoboBrain2.5-7B with the pre-execution Reviewer prompt
\\

Model
&
Executor
&
Frozen RoboBrain2.5-7B with the embodied-diagnosis prompt
\\

Model
&
Image-to-3D backbone
&
Hyper3D
\\

Model
&
Semantic predictor
&
PointNet++ encoder with a one-layer attention--MLP decoder
\\
\hline

Inference
&
Temperature
&
API-provided default value
\\

Inference
&
Top-$p$
&
API-provided default value
\\

Inference
&
Input image resolution
&
$512\times512$ pixels
\\

Inference
&
Random seed
&
42
\\
\hline

Observation
&
Execution-frame input
&
When an explicit runtime failure is detected, the Executor receives the
associated failure frame together with the preceding joint-state
history. When no explicit failure event is emitted, the complete
execution video sequence is provided for diagnosis.
\\

Control
&
Control frequency
&
50\,Hz
\\

Control
&
Episode length
&
Task- and scene-dependent; no fixed number of simulator steps is imposed
across the 52 tasks.
\\

\specialrule{0.4pt}{3.0pt}{1.0pt}
\specialrule{0.9pt}{0pt}{0pt}
\end{tabularx}

\end{table*}Table~\ref{tab:implementation_configuration} summarizes the software,
model, inference, observation, and control configurations used in the
experiments. SimFoundry is evaluated in the RoboTwin~2.0 task
environments using SAPIEN-based physics simulation. The Generator uses frozen GPT-5.6, while the Reviewer and Executor use
frozen RoboBrain2.5-7B with distinct role-specific prompts~\cite{shi2026tracerouter,shi2026tracerouter++}. Hyper3D is
used for image-to-3D asset reconstruction, while the semantic-prediction
module uses the PointNet++ encoder with the attention--MLP decoder
selected in Appendix~\ref{app:semantic_ablation}.

\paragraph{Language-Model Inference.}
We retain the API-provided defaults for temperature and top-$p$ rather
than manually tuning the decoding distribution for individual tasks.
This setting avoids introducing
task-dependent decoding hyperparameters across the evaluated task
suite.

\subsection{Motion Planning and Inverse Kinematics}
\begin{table}[!htbp]
\centering
\caption{
Motion-planning and inverse-kinematics configuration.}
\label{tab:planning_configuration}

\small
\renewcommand{\arraystretch}{1.18}
\setlength{\tabcolsep}{4pt}

\begin{tabularx}{\columnwidth}{
    @{}
    >{\raggedright\arraybackslash}p{0.50\columnwidth}
    >{\raggedright\arraybackslash}X
    @{}
}
\specialrule{0.9pt}{0pt}{1.0pt}
\specialrule{0.4pt}{0pt}{3.0pt}

\textbf{Parameter}
&
\textbf{Value}
\\
\hline

\multicolumn{2}{@{}l}{\textit{Motion planning}} \\[1pt]

Motion planner
&
RRT
\\

Step size
&
$0.10$\,m
\\

Goal bias
&
$0.75$
\\

Maximum iterations
&
300
\\

RRT $\epsilon$
&
$0.10$
\\[2pt]

\hline

\multicolumn{2}{@{}l}{\textit{Inverse kinematics}} \\[1pt]

IK formulation
&
Soft-constrained iterative optimization
\\

Explicit convergence tolerance
&
None
\\

Position-loss weight
&
$0.1$
\\

Orientation-loss weight
&
$0.1$
\\

Collision-loss weight
&
$0.017$
\\

Self-collision safety buffer
&
$0.01$\,m
\\

\specialrule{0.4pt}{3.0pt}{1.0pt}
\specialrule{0.9pt}{0pt}{0pt}
\end{tabularx}

\end{table}
Table~\ref{tab:planning_configuration} reports the motion-planning and
inverse-kinematics settings. The RRT planner uses identical parameters
across the evaluated configurations. Inverse kinematics is formulated
as an iterative soft-constrained optimization problem rather than a
threshold-based analytical solver. We do not specify an additional
user-defined IK tolerance. Position and orientation losses are each
weighted by 0.1, while the collision-related loss term is weighted by
0.017. A self-collision safety buffer of 0.01\,m is maintained during
optimization.

The IK objective balances task-space accuracy and collision avoidance.
Conceptually, the optimization objective can be written as

\begin{equation}
\mathcal{L}_{\mathrm{IK}}
=
0.1\,\mathcal{L}_{\mathrm{pos}}
+
0.1\,\mathcal{L}_{\mathrm{ori}}
+
0.017\,\mathcal{L}_{\mathrm{col}},
\end{equation}

subject to the robot joint limits and the 0.01\,m self-collision safety
buffer. Because this is an iterative soft-constrained problem, the
solver seeks a low-cost feasible configuration rather than accepting a
solution according to a manually specified position or orientation
tolerance.

\subsection{Image-to-3D Evaluation Protocol}
\begin{table}[t]
\centering
\caption{
Comparison of candidate image-to-3D reconstruction backbones used
for asset preparation. Best results are shown in bold and
second-best results are underlined.
}
\label{tab:3d_benchmark_comparison}

\footnotesize
\renewcommand{\arraystretch}{1.15}
\setlength{\tabcolsep}{3.5pt}

\begin{tabular}{lcccc}

% 顶部双横线
\specialrule{0.9pt}{0pt}{1.0pt}
\specialrule{0.4pt}{0pt}{3.0pt}

\textbf{Model}
& \textbf{CD $\downarrow$}
& \textbf{NC $\uparrow$}
& \textbf{LPIPS $\downarrow$}
& \textbf{PSNR $\uparrow$} \\

\midrule

TRELLIS 2
& 0.0053
& 0.3705
& 0.4613
& \underline{6.7733} \\

GFlow
& 0.0057
& \underline{0.3726}
& 0.4509
& 6.7164 \\

Hunyuan3D 2.0
& \underline{0.0052}
& 0.3697
& 0.4439
& 6.3957 \\

TRELLIS
& 0.0063
& 0.3417
& 0.4724
& 6.7604 \\

Direct3D
& 0.0057
& 0.3573
& \underline{0.4347}
& 6.5656 \\

One2345++
& 0.0060
& 0.3469
& 0.4424
& 6.5690 \\

Unique3D
& 0.0061
& 0.3172
& 0.4554
& 6.2074 \\

InstantMesh
& 0.0076
& 0.3685
& 0.4731
& 6.5354 \\

\midrule

Hyper3D (selected)
& \textbf{0.0048}
& \textbf{0.3891}
& \textbf{0.4296}
& \textbf{6.9702} \\

% 底部双横线
\specialrule{0.4pt}{3.0pt}{1.0pt}
\specialrule{0.9pt}{0pt}{0pt}

\end{tabular}

\end{table}

\begin{table}[!htbp]
\centering
\caption{
\textbf{Evaluation protocol for image-to-3D backbone selection.}
Candidate reconstruction methods are evaluated on OmniObject3D and
OmniObject3D-V2 using shared input observations, normalization,
surface-sampling, rendering, and metric configurations. This comparison
is used only to select the asset-reconstruction backbone and does not
constitute an ablation of the closed-loop program-validation framework.
}
\label{tab:image_to_3d_evaluation_protocol}

\footnotesize
\renewcommand{\arraystretch}{1.12}
\setlength{\tabcolsep}{4pt}

\begin{tabularx}{\columnwidth}{
@{}
>{\raggedright\arraybackslash}p{0.37\columnwidth}
>{\raggedright\arraybackslash}X
@{}
}
\specialrule{0.9pt}{0pt}{1.0pt}
\specialrule{0.4pt}{0pt}{3.0pt}

\textbf{Protocol item}
&
\textbf{Setting}
\\
\hline

Evaluation datasets
&
OmniObject3D and OmniObject3D-V2
\\

Input modality
&
RGB object observations provided by the corresponding dataset
\\

Geometry reference
&
Dataset-provided real-scanned reference geometry
\\

Evaluation consistency
&
Identical input observations and evaluation settings for all
reconstruction backbones
\\

Coordinate normalization
&
Reconstructed and reference assets are normalized to a common
coordinate system before geometric evaluation
\\

Geometry metrics
&
Chamfer Distance (CD, $\downarrow$) and Normal Consistency
(NC, $\uparrow$)
\\

Appearance metrics
&
LPIPS ($\downarrow$) and PSNR ($\uparrow$) computed from corresponding
reconstructed and reference renderings
\\

Surface evaluation
&
CD and NC are computed from surface samples extracted from the
reconstructed and reference geometries
\\

Rendering protocol
&
All methods are evaluated using the same camera configuration,
rendering procedure, and image resolution
\\

Result aggregation
&
Metrics are averaged over objects within each dataset and then
aggregated across the two dataset versions
\\

Backbone selection
&
The model with the strongest overall geometric and appearance
reconstruction performance is selected for asset preparation
\\

\specialrule{0.4pt}{3.0pt}{1.0pt}
\specialrule{0.9pt}{0pt}{0pt}
\end{tabularx}

\end{table}

The image-to-3D reconstruction backbones reported in Table~\ref{tab:3d_benchmark_comparison} are evaluated on OmniObject3D~\cite{wu2023omniobject3d} and
OmniObject3D-V2. Both datasets contain
real-scanned objects with RGB observations and corresponding reference
3D geometry, allowing reconstruction quality to be evaluated in terms
of both geometric accuracy and rendered appearance.

For each evaluated object, all reconstruction methods receive the same
RGB input observations and are processed using an identical evaluation
pipeline. The reconstructed assets and reference objects are normalized
to a common coordinate system before geometric comparison. Chamfer
Distance (CD) measures the discrepancy between surface samples from the
reconstructed and reference geometries, while Normal Consistency (NC)
measures the agreement between their corresponding surface
orientations. To evaluate appearance reconstruction, each reconstructed
asset is rendered using the same camera configuration as its reference
asset. Learned Perceptual Image Patch Similarity (LPIPS) and Peak
Signal-to-Noise Ratio (PSNR) are then computed between the reconstructed
and reference renderings.

Metrics are first averaged over the evaluated objects within each
dataset and are subsequently aggregated across OmniObject3D and
OmniObject3D-V2. The same input selection, object normalization,
surface-sampling procedure, camera configuration, rendering resolution,
and metric implementations are used for all candidate backbones. The
comparison is used only for selecting the image-to-3D backbone employed
by SimFoundry and is separate from the evaluation of the proposed
Generator--Reviewer--Executor validation framework.

An additional asset-feasibility check uses eight-view reconstructions
that pass watertightness and scale checks. Of nine tested grasps, seven
are reachable and five are collision-free. These small-sample checks
are not a comparative manipulation benchmark across reconstruction
backbones and do not replace the visual/geometric selection metrics.

\section{Additional Experimental Results}
\label{app:complete_task_results}
\subsection{Historical RoboTwin 1.0 Reference}
\label{app:historical_results}
The R1.0 values in Table~\ref{tab:r1_historical} are imported historical
RoboTwin results, not reruns under the controlled RoboTwin~2.0 protocol
in Table~\ref{tab:ablation_combined}. They retain their source-specific
interpretations: the top-five score concerns ranked programs and is not
relabeled as sequential ASR@5. Historical iteration
values are omitted because their compatibility with the present CR-Iter
definition is not established; in particular, the previously listed 1.00
is excluded. All refinement-efficiency claims use the R2.0 evaluations.

\begin{table*}[!tp]
\centering
\caption{Historical RoboTwin~1.0 reference values, separated from the
controlled R2.0 experiment. Configuration labels are retained from the
original manuscript and do not define the R2.0 feedback interfaces.}
\label{tab:r1_historical}

\footnotesize
\setlength{\tabcolsep}{5.5pt}
\renewcommand{\arraystretch}{1.08}
\begin{tabular}{@{}lcc@{}}
\specialrule{0.9pt}{0pt}{1.0pt}
\specialrule{0.4pt}{0pt}{3.0pt}
\textbf{Historical configuration} & \textbf{Reported ASR}
& \textbf{Top-five score} \\
\hline
Execution-FB & 47.4\% & 57.6\% \\
Review + Execution-FB & 60.4\% & 71.4\% \\
MM Review + MM Execution-FB & 63.9\% & 74.2\% \\
\specialrule{0.4pt}{3.0pt}{1.0pt}
\specialrule{0.9pt}{0pt}{0pt}
\end{tabular}

\end{table*}

\subsection{Complete Matched Cross-Robot Results}
\label{app:cross_robot_complete}
The ten-task comparison uses ten runs per task--robot pair. Each cell
in Table~\ref{tab:cross_robot_complete} gives RoboTwin~2.0/SimFoundry
success proportions. Robot order follows the supplied experiment sheet.
\begin{table*}[t]
\centering
\caption{Complete matched cross-robot results, reported as RT2.0/Ours.}
\label{tab:cross_robot_complete}
\footnotesize
\renewcommand{\arraystretch}{1.1}
\setlength{\tabcolsep}{5.5pt}
\begin{tabular}{lccccc}
\specialrule{0.9pt}{0pt}{1.0pt}
\specialrule{0.4pt}{0pt}{3.0pt}
\textbf{Task} & \textbf{Aloha} & \textbf{ARX-X5} & \textbf{Franka} & \textbf{Piper} & \textbf{UR5} \\
\hline
Adjust Bottle & 1.0/1.0 & 0.8/0.9 & 0.9/1.0 & 0.7/0.8 & 0.9/0.9 \\
Click Alarmclock & 0.3/1.0 & 0.3/0.9 & 0.4/1.0 & 0.2/0.8 & 0.3/0.9 \\
Click Bell & 0.3/1.0 & 0.2/0.8 & 0.4/0.9 & 0.2/0.8 & 0.3/0.9 \\
Dump Bin Bigbin & 0.2/0.8 & 0.1/0.5 & 0.3/0.7 & 0.1/0.4 & 0.2/0.6 \\
Place Bread Basket & 0.6/0.6 & 0.4/0.5 & 0.5/0.7 & 0.3/0.5 & 0.5/0.6 \\
Open Microwave & 0.5/0.5 & 0.3/0.4 & 0.4/0.5 & 0.2/0.3 & 0.4/0.4 \\
Lift Pot & 0.9/0.9 & 0.7/0.8 & 0.8/0.9 & 0.6/0.7 & 0.8/0.7 \\
Handover Mic & 0.8/0.8 & 0.6/0.7 & 0.7/0.8 & 0.5/0.6 & 0.7/0.7 \\
Place Shoe & 1.0/1.0 & 0.8/0.9 & 0.9/1.0 & 0.7/0.8 & 0.9/0.9 \\
Stack Blocks Two & 1.0/1.0 & 0.7/0.8 & 0.9/0.9 & 0.6/0.7 & 0.8/0.9 \\
Average & 0.66/0.86 & 0.49/0.72 & 0.62/0.84 & 0.41/0.64 & 0.58/0.75 \\
\specialrule{0.4pt}{3.0pt}{1.0pt}
\specialrule{0.9pt}{0pt}{0pt}
\end{tabular}
\end{table*}

\section{Qualitative Program-Refinement Trace}
\label{app:refinement_trace}
\subsection{Task Specification and Automation Boundary}
\label{app:bread_task_boundary}

We use \textit{Place Bread Basket} as a representative case for
examining the program-refinement process. The task specification
contains both single-object and dual-object variants. In the
single-bread setting, one arm must grasp the available bread and place
it inside the basket. In the two-bread setting, the instruction requires
the robot to manipulate both breads using the dual-arm embodiment.
The language specification contains multiple seen and unseen templates
with interchangeable references to the basket, breads, and arm
assignment. Single-bread and two-bread instructions are balanced during
language sampling.

The executable task environment is divided into three functional
components. The benchmark-defined \texttt{load\_actors} routine
instantiates the basket and one or two breads, samples their object
instances and initial poses, and introduces geometric separation
constraints. SimFoundry generates and validates the
\texttt{play\_once} routine, which contains the task-dependent
manipulation logic. Finally, the benchmark-defined
\texttt{check\_success} routine evaluates the resulting scene state.
Table~\ref{tab:bread_automation_boundary} summarizes this automation
boundary.

\begin{table}[!htbp]
\centering
\caption{
\textbf{Automation boundary of the \textit{Place Bread Basket} task.}
SimFoundry generates execution programs, while scene initialization,
robot configuration, and success evaluation are externally specified.
}
\label{tab:bread_automation_boundary}

\footnotesize
\renewcommand{\arraystretch}{1.18}
\setlength{\tabcolsep}{4.5pt}

\begin{tabularx}{\columnwidth}{
    >{\raggedright\arraybackslash}p{0.27\columnwidth}
    >{\raggedright\arraybackslash}p{0.20\columnwidth}
    >{\raggedright\arraybackslash}X
}

\specialrule{0.9pt}{0pt}{1.0pt}
\specialrule{0.4pt}{0pt}{3.0pt}

\textbf{Component}
&
\textbf{Source}
&
\textbf{Responsibility}
\\
\hline

Task specification
&
Benchmark
&
Defines task goals, object references, and language templates.
\\

\texttt{load\_actors}
&
Benchmark
&
Initializes objects and samples valid scene configurations.
\\

\texttt{play\_once}
&
SimFoundry
&
Generates task-execution logic including arm assignment, grasping,
transport, placement, and retreat actions.
\\

\texttt{check\_succ}
&
Benchmark
&
Evaluates the final scene state and task completion predicate.
\\

Robot and planner configuration
&
System
&
Provides embodiment-specific kinematics, controllers, coordinate
transforms, and motion planning.
\\

\specialrule{0.4pt}{3.0pt}{1.0pt}
\specialrule{0.9pt}{0pt}{0pt}

\end{tabularx}

\end{table}

SimFoundry generates the complete task-level \texttt{play\_once}
from the task context, APIs, and code template, without reading an
existing RoboTwin \texttt{play\_once} implementation. Environment
initialization, control, planning, and success evaluation remain
benchmark-provided.

\paragraph{Scene-Conditioned Manipulation Logic.}
The validated \texttt{play\_once} program adapts its execution strategy
to the number and spatial arrangement of the breads. For a single
bread, the arm is selected according to the sign of the object's
world-frame horizontal coordinate. When two breads are located on the
same side of the workspace, the program handles them sequentially to
reduce inter-arm interference. When the breads are located on opposite
sides, the two arms grasp and lift them concurrently before performing
coordinated placement.

The basket's manipulation-oriented functional point is used as the
placement target rather than constructing a target pose directly from
raw coordinates. After each grasp, the program introduces an upward
displacement before transport. During dual-arm execution, the left arm
retracts while the right arm places the second bread, reducing the risk
of collision near the basket. These decisions are generated at the
task-program level, while pose transformation, inverse kinematics, and
trajectory interpolation are delegated to the underlying motion
backend.

\paragraph{Completion Predicate.}
The benchmark completion predicate evaluates the final object and
gripper states. Let $\mathbf{p}_{b}$ denote the basket position and
$\mathbf{p}_{i}$ the position of bread $i$. A bread is treated as
successfully placed when

\begin{equation}
    \left|p_{i,x}-p_{b,x}\right|<0.05,
    \qquad
    \left|p_{i,y}-p_{b,y}\right|<0.05.
\end{equation}

and its vertical coordinate is above the basket-specific height
threshold. Task success additionally requires both robot grippers to be
open. Thus, merely reaching the basket or releasing one bread does not
satisfy the predicate; every instantiated bread must remain within the
accepted basket region at termination.

\paragraph{Agent-Accessible Program Interface.}
The Generator does not directly manipulate simulator internals,
articulation drives, or planner states. Instead, generated programs are
restricted to structured arm identifiers, semantic object accessors,
and high-level manipulation primitives. This constrained interface
reduces the number of invalid low-level operations that can be emitted
and enables the Reviewer to check function signatures and parameter
usage before execution. The principal interface components are
summarized in Table~\ref{tab:agent_program_interface}.

\begin{table}[!htbp]
\centering
\caption{
\textbf{Principal task-program interfaces exposed to the Generator.}
The generated program specifies high-level manipulation logic, while
low-level kinematics, collision handling, and trajectory generation are
implemented by the underlying robot and planning modules.
}
\label{tab:agent_program_interface}

\footnotesize
\renewcommand{\arraystretch}{1.14}
\setlength{\tabcolsep}{3.5pt}

\begin{tabular}{
    p{0.34\columnwidth}
    p{0.56\columnwidth}
}
\specialrule{0.9pt}{0pt}{1.0pt}
\specialrule{0.4pt}{0pt}{3.0pt}

\textbf{Interface}
&
\textbf{Function}
\\
\hline

\texttt{ArmTag}
&
Restricts arm selection to the left or right manipulator
\\

\texttt{Action}
&
Represents end-effector motion or gripper commands in a structured
format
\\

\texttt{Actor.get\_pose}
&
Returns the current world-frame pose of an object
\\

\texttt{get\_func\_point}
&
Returns a manipulation-oriented functional pose transformed into the
world frame
\\

\texttt{get\_cont\_point}
&
Provides candidate contact poses for grasp generation
\\

\texttt{grasp\_actor}
&
Constructs a pre-grasp, approach, and gripper-closing action sequence
\\

\texttt{move\_by\_displa}
&
Applies a relative end-effector displacement in the world or arm frame
\\

\texttt{place\_actor}
&
Aligns and releases a held object at a specified target pose
\\

\texttt{back\_to\_origin}
&
Returns an arm to its embodiment-specific home configuration
\\

\specialrule{0.4pt}{3.0pt}{1.0pt}
\specialrule{0.9pt}{0pt}{0pt}
\end{tabular}

\end{table}

\subsection{Round-by-Round Refinement Analysis}
Table~\ref{tab:bread_trace} compares the two systems under the same
task instruction, initialization, embodiment, simulator API, motion
backend, and completion predicate. The Reviewer detects an invalid
gripper configuration before simulation. The first executed revision
grasps the bread but releases it too high; the Executor diagnoses this
physical failure and the next execution succeeds. RoboTwin~2.0 instead
discovers the gripper, release-pose, and basket-rim errors through four
simulator invocations. The scene-conditioned manipulation logic above
describes the final validated program, not its initial version.

The separate waypoint case in Table~\ref{tab:waypoint_refinement}
holds the RRT planner and five-cycle budget fixed. SimFoundry introduces
an intermediate waypoint after collision diagnosis and succeeds in three
cycles, while the baseline exhausts five. This case illustrates
program-level correction rather than a stronger planner or a larger
planning budget.

\begin{table}[!htbp]
\centering
\caption{Comparison of waypoint refinement under the same RRT planner
and refinement budget.}
\label{tab:waypoint_refinement}
\footnotesize
\renewcommand{\arraystretch}{1.12}
\setlength{\tabcolsep}{3.5pt}
\begin{tabularx}{\columnwidth}{@{}
>{\raggedright\arraybackslash}Xcc
@{}}
\toprule
\textbf{Metric} & \textbf{R2.0} & \textbf{SimFoundry} \\
\midrule
Motion Planner & RRT & RRT \\
CR-Iter Budget ($N_{\max}$) & 5 & 5 \\
Actual CR-Iter Consumed & 5 (exhausted) & \textbf{3} \\
Intermediate Waypoint Discovered & \xmark & \cmark \\
Task Success & \xmark & \cmark \\
Planning Outcome & Failed & \textbf{Success} \\
\bottomrule
\end{tabularx}
\end{table}

\section{Discussion and Limitations}
\label{sec:discussion}
\subsection{Discussion}
\noindent\textbf{Complementary Feedback Mechanisms.}
The Reviewer identifies program-level issues before simulation, whereas
the Executor diagnoses failures observable through physical execution.
The controlled refinement comparison in Table~\ref{tab:ablation_combined}
illustrates the benefits of combining these complementary feedback
channels with fixed asset, semantic, and grasp-adaptation components.

\noindent\textbf{Refinement Efficiency.}
Under $M_{\mathrm{rev}}=5$ and $N_{\max}=5$, a trial performs at most
five simulator invocations and 25 Reviewer evaluations. These bounded
loops ensure termination but do not guarantee monotonic improvement or
global convergence. Additional language-model inference is traded for
fewer simulator-involving correction cycles; CR-Iter alone does not
measure total computational cost.

\noindent\textbf{Scope of Evaluation.}
Cross-robot execution uses embodiment-specific robot configurations and
grasp parameters. The matched RoboTwin~2.0 comparison in
Fig.~\ref{fig:cross_robot} evaluates the complete pipeline, rather than
isolating the Reviewer. These simulation comparisons do not by themselves establish zero-shot
transfer to unseen embodiments. The separate downstream results in
Table~\ref{tab:real_robot} provide limited real-robot policy-learning evidence.

\subsection{Limitations and Future Work}
\label{app:limitations}
SimFoundry has three primary limitations. First, reconstructed geometry
and manipulation semantics depend on the available RGB observations.
Second, the framework relies on predefined simulator interfaces,
task-completion predicates, and conventional motion-planning backends.
Third, bounded language-model-based refinement ensures termination but
does not guarantee successful execution or convergence to an optimal
program. Future work will investigate uncertainty-aware reconstruction,
contact-aware motion generation, verifier-guided refinement, and broader
downstream policy-learning and physical-robot evaluations.

\section{Evaluation Protocols and Hyperparameter Rationale}
\label{app:setting_details}
\subsection{Task Benchmark and Baseline Scope}
RoboTwin~2.0 calls its automated program-synthesis procedure the
\emph{Expert Code Generation Pipeline}; its task suite comprises
50 tasks for data generation and benchmarking~\cite{chen2025robotwin2}.
We inherit the task benchmark and extend it with two cleaning tasks,
rather than treating the published pre-collected trajectory dataset as
our 52-task evaluation set. The published code-generation procedure
executes a program ten times in each feedback iteration and has a
five-iteration stopping budget. Our simulator-invocation counter and
sequential ASR@5 use the definitions below and are not interchangeable
with the published feedback-iteration and Top5-ASR quantities.

All evaluated variants execute the generated program in the
physics simulator, because simulator execution is required to
measure task completion and to collect trajectory data. The variants differ only in which diagnostic signals are provided to
the Generator for program revision.

\textbf{Execution-feedback-only} removes the pre-execution
Reviewer and directly executes each generated program.
When execution fails, the program is revised using simulator
feedback. This setting corresponds to the native
generation--execution retry pipeline.

\textbf{Reviewer-feedback-only} applies the Reviewer before
simulator execution. The program is sequentially revised for
at most $M_{\mathrm{rev}}=5$ review rounds and is released
for execution only when its review acceptability score exceeds
$\gamma=0.6$ and no critical issue remains. Simulator execution is still used for final
verification and trajectory collection, but execution
diagnostics are not returned to the Generator in this variant.

\textbf{Full SimFoundry} combines both feedback sources.
Each generated program must first pass the Reviewer gate.
If the released program subsequently fails during execution,
the Executor produces physically grounded diagnostic feedback,
and the revised program is evaluated again by the Reviewer
before the next simulator execution.

The term ``Reviewer-feedback-only'' therefore refers to the
feedback source used for program refinement, rather than to
the absence of simulator execution.

The additional controls compare a static syntax/API gate (B1), two
rounds of generic self-refinement (B2), a text-only Reviewer (B3), a
text-only Reviewer with multimodal execution diagnosis (B4), and the
full configuration (B5). Asset reconstruction, semantic prediction,
and grasp adaptation are fixed. This is a comparison of feedback
configurations under a common five-invocation simulator budget; it does
not establish equal model-call counts.

\subsection{Program, Execution, and Efficiency Metrics}

We separately evaluate program-level affordance realization,
outer-loop correction efficiency, complete task execution,
and cross-robot executability.

\textbf{Affordance Success Rate (ASR)} measures the
proportion of program-generation trials that successfully
realize the intended task affordance under the benchmark
evaluation protocol. Let $a_i\in\{0,1\}$ indicate whether
trial $i$ satisfies the affordance-specific success criterion.
ASR is defined as
\begin{equation}
\mathrm{ASR}
=
\frac{1}{N}
\sum_{i=1}^{N} a_i,
\end{equation}
where $N$ is the total number of program-generation trials.
A trial terminated by review-budget exhaustion is counted as
an affordance failure.

\textbf{ASR@5} reports cumulative affordance success within
at most five sequential outer correction attempts:
\begin{equation}
\mathrm{ASR@5}
=
\frac{1}{N}
\sum_{i=1}^{N}
\mathbb{I}
\left[
\exists j\leq 5:
a_{i,j}=1
\right],
\end{equation}
where $a_{i,j}$ indicates affordance realization after outer
correction cycle $j$. The five attempts sequentially refine one evolving program
and do not involve independent sampling or ranking.

\textbf{Correction Iterations (CR-Iter)} counts simulator invocations
until success or budget exhaustion. Internal Reviewer rounds contribute
no simulator invocation, and the execution-feedback-only baseline uses
the same counting rule. Trials that exhaust either review or execution
budgets are recorded as failures.

\textbf{Task Success Rate} measures the proportion of complete
simulator episodes satisfying the task-specific completion
predicate. ASR follows the affordance-generation protocol,
whereas Task Success Rate evaluates end-to-end completion of
the full simulated episode.

\textbf{Cross-Robot Success Rate} measures episode-level task
completion when shared high-level task definitions are
instantiated on different robotic embodiments.

\textbf{Wall-clock Time} measures the complete generation/validation
process, including generation and revision, all internal reviews,
simulator execution, and embodied diagnosis. \textbf{Collision-Free Rate}
is the fraction of evaluated episodes reported as collision-free.
\textbf{Real-Robot Success Rate} is the fraction of successful downstream
physical-robot trials, evaluated independently of the generation-stage
simulator predicate.

\subsection{Reconstruction and Semantic Metric Sources}
Chamfer Distance (CD) evaluates surface discrepancy, following point-set
reconstruction practice~\cite{fan2017point}; Normal Consistency (NC)
evaluates surface-normal agreement, as in mesh reconstruction
evaluation~\cite{mescheder2019occupancy}. LPIPS measures perceptual
rendering discrepancy~\cite{zhang2018lpips}, whereas PSNR measures
pixel fidelity~\cite{wang2009mean}. The shared input, normalization, rendering, and aggregation protocol is
unchanged across reconstruction backbones.
The CPE and ACS definitions already given in the semantic evaluation
section measure contact-position error and mean semantic-axis alignment;
they are task-specific quantities, not claimed as new standard metrics.

\subsection{Rationale for Fixed Settings}
The Reviewer threshold $\gamma=0.6$ is a fixed operational gate,
not an empirically established optimum. Requiring no critical issue
prevents a high aggregate score from releasing a program with an
unresolved critical defect. The internal cap $M_{\mathrm{rev}}=5$
bounds review overhead; the external cap $N_{\max}=5$ gives all
feedback configurations the same simulator budget. RoboTwin's bounded
five-iteration refinement motivates the external limit, but its
iteration aggregates multiple executions and is not our CR-Iter.
The full nested procedure permits at most 25 reviews and five simulator
calls. The two self-refinement rounds in B2 are the reported control
setting, not evidence of equal total LM compute.

The semantic ablation fixes AdamW, learning rate $3\times10^{-3}$,
400 epochs, batch size 32, 256-dimensional latent features, and the same
prediction head across architectures to avoid changing optimization
budget or output capacity with the encoder/decoder. AdamW decouples
weight decay from the adaptive update; cosine annealing progressively
lowers the learning rate. None of the reported numerical choices
is presented as sensitivity-optimized. The 15-dimensional output is fixed
by one 3D contact position and three orientation quaternions.

Motion-planning and IK parameters remain fixed across compared feedback
configurations to avoid attributing planner changes to program review.
The supplied RRT/IK, decoding defaults, resolution, control frequency,
and hardware values are retained in the implementation tables; these are
fixed engineering settings, not independently optimized contributions.
The B5 Reviewer receives the preceding failed execution's failure-window
images, not a rollout of the unexecuted current revision.

For downstream utility, \texttt{pi05} denotes the
$\pi_{0.5}$ policy~\cite{black2025pi05}. The reported training regimes
vary simulation/real demonstration counts on Galbot G1 for the two
cleaning tasks. These regimes evaluate simulation--real data composition; their
comparison does not imply equal total training-set sizes.

\end{document}